\documentclass[journal]{IEEEtran}

\usepackage{hyperref}
\usepackage{graphicx}
\usepackage{graphicx}
\usepackage{amsmath}
\usepackage{amssymb}

\usepackage{tabularx,booktabs}
\usepackage{multirow}
\usepackage{longtable}
\usepackage{makecell}

\usepackage{xcolor}

\usepackage{enumitem}
\usepackage{array,booktabs,xcolor}
\usepackage{graphicx}

\usepackage{pgfplots}
\usepgfplotslibrary{fillbetween}
\pgfplotsset{compat=1.18}

\usepackage{enumitem}

\usepackage{acro}
\acsetup{format/short = \small}
\NewDocumentCommand{\acro}{m O{#1} m}{%
    \DeclareAcronym{#1}{
        short = {#2},
        long  = {#3}
    }%
}
\acro{KG}{Knowledge Graph}
\acro{PSG}{Panoptic Scene Graph}
\acro{SG}{Scene Graph}
\acro{TSG}{Traffic Scene Graph}

\acro{HP}{Hazard Prioritization}
\acro{IR}{Information Retrieval}
\acro{KGE}{Knowledge Graph Embedding}
\acro{PredCls}{Predicate Classification}
\acro{PS}{Panoptic Segmentation}
\acro{PSGG}{Panoptic Scene Graph Generation}
\acro{SGCls}{Scene Graph Classification}
\acro{SGDet}{Scene Graph Detection}
\acro{SGG}{Scene Graph Generation}
\acro{SOD}{Salient Object Detection}
\acro{SOR}{Salient Object Ranking}
\acro{TSGG}{Traffic Scene Graph Generation}
\acro{TTSGG}{Temporal Traffic Scene Graph Generation}

\acro{2D}{two-dimensional}
\acro{3D}{three-dimensional}
\acro{ADAS}{advanced driver assistance system}
\acro{AV}{autonomous vehicle}
\acro{BEV}{bird's-eye view}
\acro{DAS}{driver assistance system}
\acro{PE}{positional encoding}
\acro{GT}{ground-truth}

\acro{CFHP}{Cognitive Fuzzy Hazards Prioritization}
\acro{ERES}{Ego-path Related Entities Selection}
\acro{GAM}{Global Attention Map}
\acro{HATS}{Hazard-Aware Traffic Scene Graph Generation}
\acro{T-HATS}{Temporal Hazard-Aware Traffic Scene Graph Generation}
\acro{RATA}{Reference-anchored Temporal Aggregation}
\acro{DAP}{Descriptor Attention and Pooling}

\acro{TFT}{Temporal Fusion Transformer}

\acro{CNN}{convolutional neural network}
\acro{DNN}{deep neural network}
\acro{GNN}{graph neural network}
\acro{LN}{layer normalization}
\acro{MLP}{multilayer perceptron}
\acro{NN}{neural network}
\acro{ReLU}{rectified linear unit}
\acro{GELU}{Gaussian error linear unit}
\acro{ResNet}{residual network}
\acro{FFN}{feedforward network}
\acro{CORN}{conditional ordinal regression for neural networks}
\DeclareAcronym{R50}{
  short = R50,
  long  = {{\small ResNet-50}}
}

\acro{BCE}{binary cross-entropy}
\acro{CE}{cross-entropy}
\acro{AUC}{area under the curve}
\acro{MAE}{mean absolute error}
\acro{P}{precision}
\acro{R}{recall}
\acro{RK}[R@$K$]{R@$K$}
\acro{mR}{mean recall}
\acro{mRK}[mR@$K$]{mR@$K$}
\acro{F1}{F1-score}
\acro{NDCG}[NDCG]{NDCG}
\acro{MRR}[MRR]{MRR}
\acro{MAP}[MAP]{MAP}
\acro{NDCGK}[NDCG@$K$]{normalized discounted cumulative gain at $K$}
\acro{MRRK}[MRR@$K$]{mean reciprocal rank at $K$}
\acro{MAPK}[MAP@$K$]{mean average precision at $K$}
\acro{AP}{average precision}
\acro{MCC}{Matthews correlation coefficient}
\acro{SD}{standard deviation}

\usepackage{xcolor}

\usepackage{tabularx, booktabs, makecell}

\usepackage{tikz}

\usepackage{booktabs,graphicx,xcolor}

\usepackage{booktabs,multirow}
\usepackage{colortbl}

\usepackage{multirow}
\usepackage{graphicx}

\title{Temporal Hazard-Aware Traffic Scene Graph Generation for Ego-Centric Hazard Reasoning}

\author{Yaoqi Huang$^1$, Julie Stephany Berrio Perez$^{2}$, Mao Shan$^1$, and Stewart Worrall$^1$

\thanks{$^1$ Authors are with the Australian Center for Robotics (ACFR), The University of Sydney, NSW, Australia.
       {\tt\small \{y.huang, m.shan, s.worrall\}@acfr.usyd.edu.au.}}%
\thanks{$2$ Author is with The University of Queensland, QLD, Australia.
       {\tt\small s.berrioperez@uq.edu.au}}%
}

\begin{document}

\IEEEaftertitletext{\vspace{-1\baselineskip}}
\maketitle

\begin{abstract}
Identifying traffic hazards requires understanding which scene entities matter to the ego vehicle, how each affects driving safety, on which side, and how urgently.
Existing traffic scene graphs either enumerate numerous triplets that obscure safety-critical hazards, or reduce relations to generic spatial positions and scalar distance weights.
A prior model highlights ego-centric, hazard-aware relations, yet operates on a single image and leaves motion cues unobserved.
We propose T-HATS, incorporating preceding clip frames to construct explicit, traffic-specific relational representations for interpretable hazard identification and prioritization.
It encodes each reference entity with heterogeneous descriptors, fusing them across time via reference-anchored attention to decode severity level and, for relevant entities, effect mechanism and relative side.
We augment 1,500 Cityscapes sequences with 37,528 entity-level severity annotations (19,320 relevant entities with additional relational attributes) via an interactive web portal combining adaptive suggestions and mask-based verification.
T-HATS matches its predecessor in relevance classification while substantially improving fine-grained reasoning. 
It raises prominence F1 from 84.1\% to 91.6\%, hazard-prioritization MRR@1 from 90.1\% to 97.1\%, relevant-entity scene-graph detection R@50 from 39.7\% to 65.3\% (62.3\% mR@50), and relation-prediction R@1 by 9.7--15.7 points across mechanism, side, and severity.
Ablations confirm the contribution of each component and show that wider temporal span outweighs higher frame density.
Additionally, a lightweight risk head on frozen outputs remains competitive on drive-disjoint Honda-571 (AUC 0.908) and leads on syn-1043 (AUC 0.988).
Overall, temporal context improves fine-grained hazard reasoning, and entity-level representations transfer to driving-risk assessment.
Code and annotations will be released upon acceptance.
\end{abstract}


\section{Introduction}

\IEEEPARstart{T}{he} development of the automobile industry has significantly enhanced the convenience of daily transportation. However, rapid growth in vehicle ownership and usage has posed considerable challenges for road safety. According to the World Health Organization \cite{WHO}, road traffic crashes cause approximately 1.16~million deaths and 20--50~million non-fatal injuries (including disabilities) each year. These accidents arise from diverse risk factors, such as surrounding road users, road infrastructure, and traffic signals, whose attributes and states further shape the resulting severity \cite{WHO}. In driving environment perception, these factors correspond to scene entities with safety-critical locations, categories, states, and contextual dependencies. Therefore, identifying these entities and modeling their influences is essential for predicting potential conflicts and supporting safer intelligent driving systems.

Advances in vehicle-mounted sensors and deep learning techniques have enabled substantial progress in fundamental perception tasks, such as \ac{PS} \cite{11536882}, \ac{3D} occupancy prediction \cite{xiaoming}, and lane detection \cite{openlane}. 
However, these studies still focus primarily on identifying individual scene elements. Although such semantic representations indicate which entities are present, they offer limited insight into how those entities relate spatially, functionally, or behaviorally to the ego vehicle and thus remain insufficient for interpreting road-safety implications.

This limitation has motivated efforts to move beyond isolated entity recognition toward more structured scene representations. \acp{SG} provide one such representation by extracting scene entities as nodes and connecting them with edges that capture their relationships \cite{yang2022psg}. However, their application to traffic scenarios is limited, mainly due to two key obstacles. First, generic visual relationships, such as `in' and `on', are insufficient to interpret the specific traffic interactions required for safety-critical decision-making \cite{HATS}. Second, dense traffic scenes can lead to numerous $\langle$\textit{entity}--\textit{relation}--\textit{entity}$\rangle$ triplets, especially in \ac{PSG} representations covering both foreground road users and background infrastructure, making it difficult to distinguish safety-critical interactions from less relevant ones.

Meanwhile, traffic studies have constructed graphs as abstract intermediate representations for subjective risk assessment \cite{9423525, HKTSG, 11431185} or risky object identification \cite{DROID}. 
Early methods often rely on simplified relational formulations. For example, some discretize spatial interactions into rigid directional or distance states using predefined intervals such as
\textit{Near~(16~ft)} \cite{9423525}, 
whereas others represent relations primarily as numerical weights for message passing without explicit semantic or functional meaning \cite{DROID}.
These graphs are also commonly task-specific and narrowly scoped, either isolating road users from static infrastructure \cite{DROID} or restricting road topology to surrounding cars across only three adjacent lanes \cite{9423525}.
More recent studies have sought to enrich these representations with prior knowledge, such as common sense \cite{HKTSG} and behavioral patterns \cite{11431185}. However, this knowledge remains largely embedded in manually designed graph structures, handcrafted relation categories, or predefined causal rules~\cite{HKTSG,11431185}, rather than in a unified, semantically explicit form.
Moreover, temporal dependencies are primarily modeled by aggregating independent per-frame graph embeddings for risk prediction \cite{CarlaSyn} instead of directly capturing entity-level temporal cues.
Consequently, although these studies advance graph-based driving-risk analysis, they remain limited in reasoning over complex, dynamic traffic interactions.

By contrast, temporal \acp{SG} offer a structurally richer and semantically more informative representation by using temporal context to model interactions \cite{STTran}. 
This temporal perspective is particularly important in traffic scenarios, where safety-critical situations are often characterized not by a single spatial configuration or static semantic class but by dynamic cues unfolding across frames, such as a car approaching the ego vehicle. As with static \ac{SGG}, most existing temporal \ac{SGG} studies target generic, everyday videos (e.g. indoor) \cite{STTran, TEMPURA, Ji2019ActionGA, TRACE} and thus lack traffic-specific relation representations and mechanisms for distinguishing safety-critical interactions from less consequential ones. 

These gaps highlight the need for an interpretable traffic-hazard reasoning framework that not only describes the presence of scene entities but also captures how they evolve over time to model their relation to the ego vehicle and the resulting road-safety impact.
In this paper, we propose \ac{T-HATS}, which incorporates temporal context from preceding frames to construct explicit, traffic-specific relational representations for safety-critical scene understanding. Specifically, it performs structured temporal modeling to heterogeneous descriptors of relevant scene entities to determine ego-centric, hazard-aware relations involving road users, road infrastructure, and traffic-control elements. 
The resulting representations also support driving-risk assessment via a dedicated head, extending entity-level relational reasoning toward safety-oriented decision-making.
Our contributions are summarized as follows.

\begin{itemize}

\item We formalize \ac{TTSGG} as a reference-anchored, ego-centric, hazard-aware reasoning task that maps historical frames to a selective graph of safety-critical entities and ego-centric relations at the reference frame, departing from exhaustive per-frame dynamic \ac{SGG} and post-hoc relation association.

\item We propose \ac{T-HATS}, pairing reference-frame-guided entity association with structured temporal modeling across heterogeneous descriptor streams. Combining learnable relative temporal bias with reference-conditioned global selection, it models how per-entity descriptors evolve across frames to jointly inform entity retention and hazard-aware relation inference.
A dedicated head aggregates entity-level representations and scene-level evidence across frames to assess clip-level driving risk.

\item We curate a Cityscapes subset with ego-centric, entity-level relation labels (effect mechanism, severity level, and relative side). To streamline consistent labeling, we develop an interactive annotation portal that supports manual identification of relevant entities, followed by adaptive $k$-nearest-neighbor suggestions and mask-based labeling and verification of relational attributes.

\end{itemize}

\section{Related Work}

\subsection{Temporal Scene Graph Generation}

Conventional \ac{SGG} approaches infer pairwise relationships among detected objects within individual images, providing structured yet temporally isolated descriptions of visual scenes \cite{STTran}. Several temporal \ac{SGG} methods have been proposed in recent years to extend this representation to videos by incorporating cross-frame dependencies \cite{STTran, TEMPURA, Ji2019ActionGA, TRACE}.
{\small STTran} \cite{STTran} proposes a spatial-temporal transformer to encode spatial context within single frames and decode visual representations across frames, demonstrating the value of temporal dependencies in relation prediction.
{\small TEMPURA} \cite{TEMPURA} further highlights temporal consistency, predictive uncertainty, and long-tailed bias in video \ac{SGG}, using object-level temporal sequence modeling and memory-guided representations to improve unbiased dynamic relation prediction. 
Meanwhile, {\small TRACE} \cite{TRACE} employs a detect-to-track paradigm as an intuitive extension from image-based to video-based \ac{SGG}, first predicting frame-level \acp{SG} and subsequently associating the detected relational instances over time to build video-level \acp{SG}.

In contrast, rather than pooling unlinked per-frame graph embeddings or associating independently detected relations post hoc, our \ac{T-HATS} aggregates associated entity-level observations from sampled preceding frames to condition both entity retention and relation inference. This yields hazard-aware \acp{TSG} centered on safety-critical entities rather than exhaustive pairwise descriptions.

\subsection{Graph-based Knowledge-Informed Traffic Risk Assessment}
Recent autonomous-driving studies use graph-based representations to model traffic scenes and temporal dependencies for driving-risk assessment. For example, {\small SG2VEC}~\cite{CarlaSyn} encodes the \ac{SG} of each frame using a \ac{GNN} and aggregates the resulting frame-level embeddings via a recurrent network to predict collisions. Such frame-level aggregation captures how the overall scene changes over time, but not entity-level temporal cues for explicit ego-centric relations.
Other approaches incorporate prior knowledge into graph construction and relation representation, differing in how that knowledge is encoded and used. 
Although {\small HKTSG}~\cite{HKTSG} is formulated as a knowledge-guided approach, it relies primarily on manually defined geometric relation categories and two pre-decomposed hierarchical subgraphs. Consequently, domain knowledge resides mainly in graph design, and the model does not directly learn from or reason over it. 
Another risk-assessment study~\cite{11431185} uses rule-based procedures to derive driving-risk fields and pedestrian-posture characteristics as cues to augment \acp{TSG}, and introduces scenario-specific causal rules to reconstruct the states of occluded or undetected traffic entities. Although it largely follows {\small HKTSG}~\cite{HKTSG} in defining relation categories, it integrates prior knowledge more explicitly at both the representation and inference levels.

However, existing methods rely on handcrafted relation categories, predefined causal rules, or rule-based, scene-dependent risk cues rather than a unified knowledge representation for explicit reasoning.
In contrast, \ac{T-HATS} integrates a traffic-accident \ac{KG} with scene evidence and models hazard-aware relations temporally instead of aggregating per-frame graphs for risk assessment.

\subsection{Temporal Attention and Fusion}

Temporal reasoning requires models to capture and aggregate information across frames while limiting the influence of redundant or uninformative content. Existing approaches address this challenge from two complementary perspectives: modeling interactions via spatiotemporal structure and accounting for heterogeneity across information streams. \ac{T-HATS} combines both perspectives by applying structured temporal attention separately to heterogeneous entity-descriptor streams.

\subsubsection{Spatiotemporal Interaction Modeling}
Non-local \acp{NN}~\cite{8578911} introduced a general mechanism to model long-range dependencies by computing each response as a weighted sum of features across all positions. Although this extends the receptive field beyond local convolutional or recurrent neighborhoods, conventional non-local operations perform generic global aggregation without explicitly selecting temporally informative observations~\cite{9706871,9009073} or differentiating feature channels~\cite{GO2024122053}. 
Dense pairwise interactions also incur quadratic computational and memory costs~\cite{GO2024122053}.
Consequently, subsequent studies have explored more structured and efficient formulations of spatiotemporal attention. {\small TimeSformer}~\cite{TimeSformer} and {\small ViViT}~\cite{9710415} factorize attention along spatial and temporal dimensions, improving accuracy, efficiency, and scalability for video classification.
By contrast, Video Swin Transformer~\cite{9878941} restricts self-attention to shifted \ac{3D} windows that encode locality as an inductive bias among spatiotemporally proximate patches, achieving a favorable speed--accuracy trade-off.
More recently, UniFormerV2 \cite{UniFormerV2} jointly captures local temporal patterns and global spatiotemporal dependencies within a unified representation, demonstrating that the two interaction scopes provide complementary benefits for scene-oriented and temporally demanding video-recognition tasks.

Our \ac{T-HATS} also avoids unrestricted global aggregation, tailoring temporal attention to entity-level reasoning rather than dense patch-based video recognition. Modeling the temporal history of each entity across separate descriptor streams, it balances soft temporal locality near the reference frame with selective long-range aggregation, without imposing hard spatiotemporal windows or globally attending over all descriptors.

\subsubsection{Heterogeneity-aware Temporal Processing}
Another line of work addresses temporal heterogeneity by decomposing inputs into complementary information streams and processing each stream according to its temporal dynamics, representational requirements, or task relevance before fusion.
For example, SlowFast Networks \cite{SlowFast} separate slow-varying semantic information from rapidly changing motion cues and assign different temporal resolutions and channel capacities to their respective processing pathways. 
Meanwhile, variable-wise formulations have been explored in time-series forecasting. \ac{TFT} \cite{TFT} treats temporal inputs as heterogeneous variables and adaptively regulates their contributions over time through variable selection, temporal attention, and gating mechanisms, providing interpretable insights into globally important variables and persistent temporal patterns. More recently, iTransformer \cite{itransformer} adopts a variable-centric representation in which the temporal history of each variable is embedded as a token and self-attention captures dependencies across variables.

Although \ac{T-HATS} shares high-level principles with dual-rate processing~\cite{SlowFast} and variable-wise modeling~\cite{TFT, itransformer}, its motivation stems from a distinct challenge, the heterogeneity of scene descriptors.
These descriptors vary across frames in availability, reliability, and informativeness. Moreover, relatively stable (e.g. semantic) and dynamic (e.g. geometric) descriptors exhibit distinct temporal characteristics, motivating descriptor-specific temporal processing and adaptive fusion for entity-level hazard-relation prediction.

\section{Methodology}

\begin{figure*}[t]
    \centering
    \includegraphics[width=\textwidth]{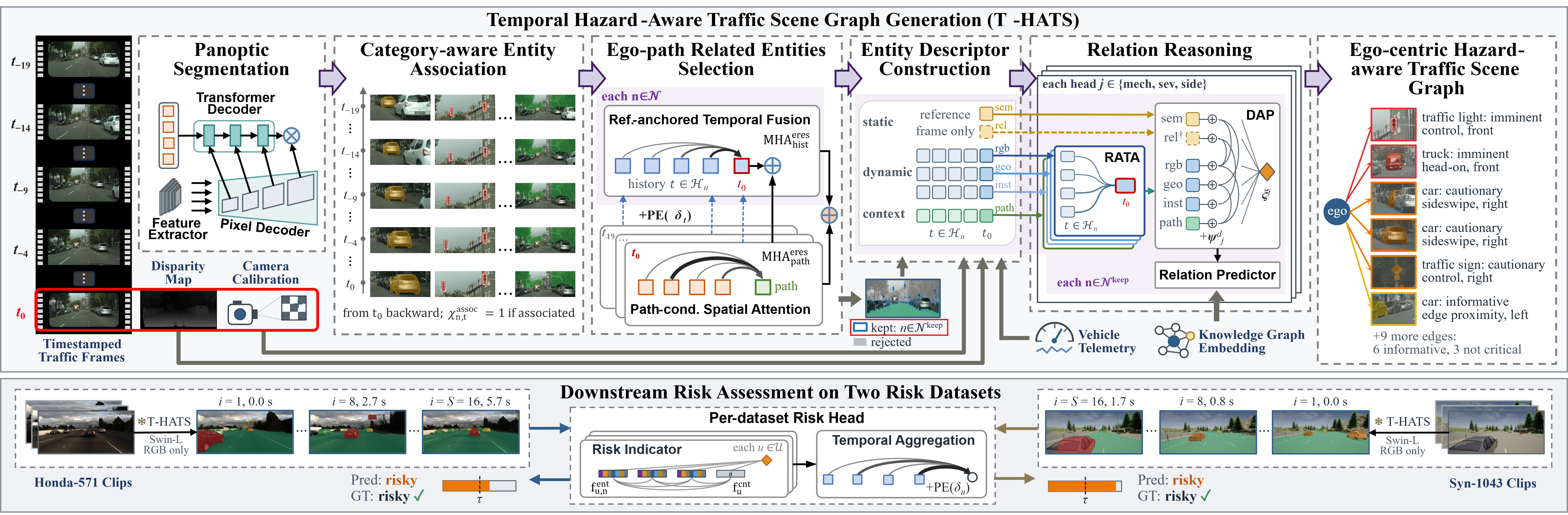}
    \par\vspace{-6pt}  
    \caption{Overview of \underline{T}emporal \underline{H}azard-\underline{A}ware \underline{T}raffic \underline{S}cene Graph Generation (T-HATS) model (top panel) and its risk-assessment application (bottom panel). Given sampled clip frames ending at the reference frame $t_0$, T-HATS starts with 1) a PS module for holistic scene perception, followed by category-aware entity association linking reference entities to their historical observations. 2) An ERES module retains relevant candidate entities, each represented by heterogeneous descriptors. Each relation head ($j\in\{\mathrm{mech},\mathrm{sev},\mathrm{side}\}$) applies its own RATA and DAP blocks to infer ego-centric relations for retained entities and highlight prominent hazards. 
    Separately, the risk head atop frozen T-HATS aggregates evidence tokens and count summaries to predict clip-level driving risk.}
    \label{fig:framework}
\end{figure*}

\subsection{Definitions and Problem Formulation}

As illustrated in Fig~\ref{fig:framework}, given a traffic clip $\{I_t\}_{t\in\mathcal{T}}$ ending at a \textit{reference frame} $t_0$, \ac{T-HATS} constructs a \ac{TSG} representing interactions between the ego vehicle and entities segmented in $I_{t_0}$. Historical frames can be sampled consecutively or sparsely to provide temporal evidence for reference-frame predictions. 
Each reference entity $n$ is assigned an ordinal severity level $y_n\in\{0,\ldots,4\}$.
For each relevant entity ($y_n\geq1$), its ego-centric relation is augmented with an effect mechanism $m_n\in\{0,\ldots,7\}$ and a relative side $s_n\in\{0,1,2\}$.

In this section, $P_{\alpha}(\mathbf{x}) =\mathbf{W}_{\alpha}\mathbf{x}+\mathbf{b}_{\alpha}$ denotes an affine map, and a two-layer \ac{MLP} contains two affine maps with an intermediate \acs{GELU} activation ($\phi_{\mathrm{GELU}}$).
\begin{equation}
\operatorname{MLP}_{\alpha}(\mathbf{x})
=
P_{\alpha,2}\!\left(
\phi_{\mathrm{GELU}}\!\left(P_{\alpha,1}(\mathbf{x})\right)\right)
\label{eq:mlp-definition}
\end{equation}
Different subscripts and superscripts denote independent parameters. The operator $\operatorname{sg}$ denotes stop-gradient, and $\oplus$ denotes concatenation, while $\odot$ denotes element-wise multiplication.

\subsection{Panoptic Segmentation and Association}

\ac{T-HATS} begins with a \ac{PS} module using Mask2Former \cite{mask2former} (omitting panoptic merging) to process the reference frame and sampled historical frames independently.
At each frame $t$, every segmented candidate $q$ is represented by a binary mask $M_{q,t}$, class logits $\boldsymbol{\ell}^\mathrm{sem}_{q,t}$, and a query embedding $\mathbf{e}_{q,t}$, alongside shared per-pixel mask features $\mathbf{F}_t$ and backbone features $\mathbf{R}_t$.

Starting from $t_0$ and proceeding backward, each reference entity $n$ is associated with at most one candidate $q_{n,t}$ per frame, with $\chi^{\mathrm{assoc}}_{n,t}\in\{0,1\}$ indicating the association availability.
Given the signed frame offset $\delta_t = t - t_0$, the index set of valid historical observations is thus defined as follows.
\begin{equation}
\mathcal H_n = \left\{
t\in\mathcal T\;\middle|\;
\delta_t<0,\;
\chi^{\mathrm{assoc}}_{n,t}=1
,\;\chi^{\mathrm{assoc}}_{n,t_0}=1
\right\}
\label{eq:eres-causal-history}
\end{equation}
For each valid association, $M^{\mathrm{ent}}_{n,t} = M_{q_{n,t},t}$ denotes the entity mask, while $M^{\mathrm{path}}_t$ denotes the binary ego-path mask.

Association follows a category-aware scheme.
For amorphous \textit{stuff} categories, whose pixels form semantic regions by class without instance-level separation \cite{PanopticSegmentation}, observations are associated by predicted semantic class.
For countable \textit{thing} instances, we use Hungarian assignment~\cite{Kuhn1955Hungarian} over eligible thing candidates.
The matching cost $J_{n,q}$ compares candidate $(q,t)$ with the most recent accepted observation $(q',t')$ of entity $n$ ($t'>t$) through a convex combination ($\tilde{w}_{\mathrm{iou}} + \tilde{w}_{\mathrm{emb}} = 1$).
\begin{equation}
\begin{aligned}
J_{n,q}
&= \tilde{w}_{\mathrm{iou}} \left(1 - \operatorname{IoU}(M_{q',t'}, M_{q,t})\right) \\
&\quad + \frac{\tilde{w}_{\mathrm{emb}}}{2} \left(1 - \cos(\mathbf{e}_{q',t'}, \mathbf{e}_{q,t})\right)
\end{aligned}
\label{eq:association-cost}
\end{equation}
Geometric and assignment-cost constraints reject infeasible matches, leaving unmatched reference entities unassociated.

\subsection{Ego-path Related Entities Selection}

The temporal \ac{ERES} module selects reference-frame entities for downstream relation reasoning and supplies a purely visual-based relevance probability $p_{n}$ for descriptor construction. It first extracts path-conditioned spatial features in each frame and then aggregates associated historical observations to refine the reference representation of each entity before scoring relevance.

\subsubsection{Path-Conditioned Spatial Encoding}

In each frame $t$, weighted pooling over the spatial feature map $\mathbf{F}_{t}$ produces the ego-path feature $\mathbf{f}^{\mathrm{path}}_{t}$,
while each candidate $q$ is encoded into $\mathbf{f}^{\mathrm{cand}}_{q,t}$ from its query embedding $\mathbf{e}_{q,t}$ and semantic posterior $\boldsymbol{\pi}_{q,t}=\operatorname{softmax}(\boldsymbol{\ell}^{\mathrm{sem}}_{q,t})$.
Here, $\Omega_t$ denotes the spatial feature grid and $w^{\mathrm{path}}_t(x)\in[0,1]$ is the resized ego-path mask weight at pixel $x$, with $\epsilon = 10^{-6}$ for numerical stability.
\begin{align}
\operatorname{Pool}(\mathbf{F}_{t},w) &= \bigl({\textstyle\sum_{x\in\Omega_{t}} w(x)\mathbf{F}_{t}(x)}\bigr) \big/ \bigl({\textstyle\sum_{x\in\Omega_{t}} w(x) + \epsilon}\bigr)
\nonumber\\
\mathbf{f}^{\mathrm{path}}_{t}
&= \operatorname{LN}_{\mathrm{path}}\!\big(P_{\mathrm{path}}\!\big(\operatorname{Pool}(\mathbf{F}_{t},w^{\mathrm{path}}_{t})\big)\big)
\label{eq:eres-path-token} \\
\mathbf{f}^{\mathrm{cand}}_{q,t}
&= \operatorname{LN}_{\mathrm{cand}}\!\big(P_{\mathrm{emb}}(\mathbf{e}_{q,t}) + P_{\mathrm{sem}}(\boldsymbol{\pi}_{q,t})\big) \nonumber
\label{eq:eres-entity-token}
\end{align}

Stacking valid candidates (excluding no-object ones) into $\mathbf{F}^{\mathrm{cand}}_{t}$, ego-path cross-attention $\operatorname{MHA}^{\mathrm{eres}}_{\mathrm{path}}$ yields a shared path context $\mathbf{f}^{\mathrm{ctx}}_{t}$ and candidate-specific attention weights $\mathbf{w}^{\mathrm{eres}}_{t}$, which modulate each candidate into a path-conditioned spatial feature $\mathbf{f}^{\mathrm{sp}}_{q,t}$ via learnable scalars $\gamma_{\mathrm{ctx}}$ and $\gamma_{\mathrm{gate}}$.
\begin{equation}
\begin{aligned}
(\mathbf{f}^{\mathrm{ctx}}_{t},\, \mathbf{w}^{\mathrm{eres}}_{t})
&= \operatorname{MHA}^{\mathrm{eres}}_{\mathrm{path}}\!\big(\mathbf{f}^{\mathrm{path}}_{t},\, \mathbf{F}^{\mathrm{cand}}_{t},\, \mathbf{F}^{\mathrm{cand}}_{t}\big) \\
\mathbf{f}^{\mathrm{sp}}_{q,t}
&= \mathbf{f}^{\mathrm{cand}}_{q,t}
+ \gamma_{\mathrm{ctx}}\mathbf{f}^{\mathrm{ctx}}_{t}
+ \gamma_{\mathrm{gate}}w^{\mathrm{eres}}_{q,t}\mathbf{f}^{\mathrm{path}}_{t}
\end{aligned}
\label{eq:eres-spatial-feature}
\end{equation}

\subsubsection{Reference-Anchored Temporal Fusion}

For each available observation $t\in\mathcal{H}_{n}\cup\{t_{0}\}$, we project its spatial feature into a temporal token $\mathbf{f}^{\mathrm{tmp}}_{n,t}$. Historical tokens ($t\in\mathcal{H}_n$) additionally receive a sinusoidal \ac{PE}~\cite{NIPS2017_3f5ee243} of their signed frame offset $\delta_t$.
\begin{equation}
\begin{aligned}
\mathbf{f}^{\mathrm{tmp}}_{n,t}
&= \phi_{\mathrm{GELU}}\big(P_{\mathrm{in}}^{\mathrm{eres}}\big(\operatorname{LN}_{\mathrm{in}}^{\mathrm{eres}}(\mathbf{f}^{\mathrm{sp}}_{q_{n,t},t})\big)\big) \\
\mathbf{f}^{\mathrm{tmp}+}_{n,t}
&= \mathbf{f}^{\mathrm{tmp}}_{n,t} + \operatorname{PE}(\delta_{t}),
\qquad t\in\mathcal{H}_{n}
\end{aligned}
\label{eq:eres-temporal-token}
\end{equation}
Reference-queried cross-attention $\operatorname{MHA}^{\mathrm{eres}}_{\mathrm{hist}}$ aggregates historical evidence $\mathbf{f}^{\mathrm{hist}}_{n}$, penalizing pre-softmax attention logits for temporally distant frames with a linear recency bias $\mathbf{b}_{n}^{\mathrm{eres}}$ of strength $\lambda_{\mathrm{rec}}$ over the maximum clip length $T_{\max}$.
\begin{align}
\mathbf{f}^{\mathrm{hist}}_{n}
&= \operatorname{MHA}^{\mathrm{eres}}_{\mathrm{hist}}\!\big(\mathbf{f}^{\mathrm{tmp}}_{n,t_{0}},\, \{\mathbf{f}^{\mathrm{tmp}+}_{n,t}\}_{t\in\mathcal{H}_{n}},\, \{\mathbf{f}^{\mathrm{tmp}+}_{n,t}\}_{t\in\mathcal{H}_{n}};\, \mathbf{b}_{n}^{\mathrm{eres}}\big) \nonumber\\
\mathbf{b}_{n}^{\mathrm{eres}} &= \{-\lambda_{\mathrm{rec}}\,|\delta_{t}| / \max(1, T_{\max}-1)\}_{t\in\mathcal{H}_{n}}
\label{eq:eres-temporal-mha}
\end{align}
Finally, we form $\widetilde{\mathbf{f}}^{\mathrm{sp}}_{n}$ by adding a zero-initialized output projection of $\mathbf{f}^{\mathrm{hist}}_{n}$ to the reference-frame spatial feature $\mathbf{f}^{\mathrm{sp}}_{q_{n,t_{0}},t_{0}}$, leaving entities without valid history unchanged.
\begin{equation}
\widetilde{\mathbf{f}}^{\mathrm{sp}}_{n}
= \begin{cases}
\mathbf{f}^{\mathrm{sp}}_{q_{n,t_{0}},t_{0}}
+ P_{\mathrm{out}}^{\mathrm{eres}}\!\big(\operatorname{LN}_{\mathrm{out}}^{\mathrm{eres}}(\mathbf{f}^{\mathrm{hist}}_{n})\big), & \mathcal{H}_{n}\neq\varnothing \\
\mathbf{f}^{\mathrm{sp}}_{q_{n,t_{0}},t_{0}}, & \mathcal{H}_{n}=\varnothing
\end{cases}
\label{eq:eres-reference-residual}
\end{equation}

\subsubsection{Relevance-based Candidate Selection}

A shared two-layer classifier maps each per-frame spatial feature and the temporally refined reference feature (each concatenated with its ego-path attention weight) to logits $\boldsymbol{\ell}^{\mathrm{eres,frame}}_{q,t}$ and $\boldsymbol{\ell}^{\mathrm{eres}}_{n}$, respectively, yielding $p_{n}$.
If $\mathcal{H}_{n}=\varnothing$, $\boldsymbol{\ell}^{\mathrm{eres}}_{n}$ automatically reduces to $\boldsymbol{\ell}^{\mathrm{eres,frame}}_{q_{n,t_{0}},t_{0}}$. 
Thresholding $p_{n}$ yields a set $\mathcal{N}^{\mathrm{keep}}$ of retained entities for relation reasoning.
During training, missed \ac{GT}-relevant entities ($n \notin \mathcal{N}^{\mathrm{keep}}$) are rescued for relation supervision with relevance signal masked $\chi^{\mathrm{rel}}_n=0$.
\begin{align}
\boldsymbol{\ell}^{\mathrm{eres,frame}}_{q,t}
&= \operatorname{MLP}_{\mathrm{eres}}\!\big(\mathbf{f}^{\mathrm{sp}}_{q,t}\oplus w^{\mathrm{eres}}_{q,t}\big) \\
\boldsymbol{\ell}^{\mathrm{eres}}_{n}
&= \operatorname{MLP}_{\mathrm{eres}}\!\big(\widetilde{\mathbf{f}}^{\mathrm{sp}}_{n}\oplus w^{\mathrm{eres}}_{q_{n,t_{0}},t_{0}}\big) \\
p_{n}
&= \operatorname{softmax}(\boldsymbol{\ell}^{\mathrm{eres}}_{n})_{1}
= \sigma\!\big(\ell^{\mathrm{eres}}_{n,1}-\ell^{\mathrm{eres}}_{n,0}\big)
\label{eq:eres-relevance-probability}
\end{align}

\subsection{Entity Descriptors}
\label{sec:descriptors}

To model each reference entity $n$ in relation to the ego vehicle, we construct a set of \textbf{ego--entity descriptors} comprising entity-specific representations and an ego-surrogate representation:
(1) time-invariant \textbf{static descriptors} characterizing persistent properties of the entity $n$ throughout the clip,
(2) time-varying \textbf{dynamic descriptors} capturing the temporal evolution of the entity $n$ across frames, and
(3) a frame-level \textbf{context descriptor} acting as a visual surrogate for the ego vehicle and shared across all entities within a frame.

\subsubsection{Static Descriptors}

We compute two static descriptors once at $t_0$ for each reference entity $n$.
\textbf{Semantic descriptor}
$\mathbf{h}^{\mathrm{sem}}_n$ encodes the reference-frame semantic posterior conditioned on the set $\mathcal{C}$ of semantic classes excluding no-object.
The \textbf{relevance descriptor} $\mathbf{h}^{\mathrm{rel}}_n$ projects the detached temporal \ac{ERES} probability $\operatorname{sg}(p_n)$, gated by the availability flag $\chi^{\mathrm{rel}}_n$.
\begin{equation}
\begin{aligned}
\bar{\boldsymbol{\pi}}_n &= \boldsymbol{\pi}_{q_{n,t_0},t_0,\mathcal{C}} / ({\textstyle\sum_{c\in\mathcal{C}} \pi_{q_{n,t_0},t_0,c}})
\\
\mathbf{h}^{\mathrm{sem}}_n
&=
\operatorname{MLP}_{\mathrm{sem}}\!\left(
\operatorname{LN}_{\mathrm{sem}}
(\bar{\boldsymbol{\pi}}_n)
\right)
\\
\mathbf{h}^{\mathrm{rel}}_n
&= \chi^{\mathrm{rel}}_n\,\operatorname{MLP}_{\mathrm{rel}}\!\big(\operatorname{sg}(p_n)\big)
\label{eq:static-descriptor}
\end{aligned}
\end{equation}

\subsubsection{Dynamic Descriptors}

For each available observation
$t\in\mathcal{H}_n\cup\{t_0\}$, we construct appearance,
instance, and geometry descriptors for the associated query $q_{n,t}$.
Specifically, the \textbf{appearance descriptor} $\mathbf{h}^{\mathrm{rgb}}_{n,t}$ pools the shared feature map over the resized entity-mask weights $w^{\mathrm{ent}}_{n,t}(x)$, while the \textbf{instance descriptor} $\mathbf{h}^{\mathrm{inst}}_{n,t}$ projects the query embedding.
\begin{equation}
\begin{aligned}
\mathbf{h}^{\mathrm{rgb}}_{n,t}
&= \phi_{\mathrm{GELU}}\!\big(P_{\mathrm{rgb}}\big(\operatorname{LN}_{\mathrm{rgb}}(\operatorname{Pool}(\mathbf{F}_t,w^{\mathrm{ent}}_{n,t}))\big)\big) \\
\mathbf{h}^{\mathrm{inst}}_{n,t}
&= \phi_{\mathrm{GELU}}\!\big(P_{\mathrm{inst}}\big(\operatorname{LN}_{\mathrm{inst}}(\mathbf{e}_{q_{n,t},t})\big)\big)
\end{aligned}
\label{eq:appearance-instance-descriptors}
\end{equation}
The \textbf{geometry descriptor} $\mathbf{h}^{\mathrm{geo}}_{n,t}$ integrates four complementary cue groups capturing image-plane placement, metric lateral offset, vehicle orientation, and clip-level kinematics.

\textit{Image-plane placement:}
Omitting $(n,t)$ subscripts on scalar entries for brevity, $\mathbf{g}_{n,t} = [c_x,\allowbreak c_y,\allowbreak b_w,\allowbreak b_h,\allowbreak \rho,\allowbreak d_{\mathrm{img}},\allowbreak \chi_{\mathrm{img}}]$ encodes image-plane localization. The normalized mask centroid $(c_x,c_y)$ and bounding-box dimensions $(b_w,b_h)$ capture position and apparent extent, while the overlap ratio $\rho$ measures the fraction of the entity mask intersecting the ego-path mask.
\begin{equation}
\rho_{n,t} = |M^{\mathrm{ent}}_{n,t} \cap M^{\mathrm{path}}_t| \big/ \max(|M^{\mathrm{ent}}_{n,t}|, 1)
\label{eq:path-overlap}
\end{equation}
To capture directional placement beyond mask overlap, we compute a signed local lateral offset $d_{\mathrm{img}}$ and its validity flag $\chi_{\mathrm{img}}\in\{0,1\}$. 
Rather than using the mask centroid, we extract a lower anchor $(a_x,a_y)$ from marginal cumulative pixel counts (midpoint of the 5th/95th horizontal percentiles for $a_x$, 95th vertical percentile for $a_y$) to suppress sensitivity to isolated boundary pixels. 
Within a horizontal band centered at $a_y$, the 10th/90th horizontal percentiles of ego-path pixels define corridor boundaries $L,R$ and half-width $w_{\mathrm{cor}} = (R-L)/2$. 
Normalizing displacement from $(L+R)/2$ by $w_{\mathrm{cor}}$ (stabilized with $\epsilon_{\mathrm{img}}=10^{-3}$) and clipping to $[-4,4]$ spans two full corridor widths ($4w_{\mathrm{cor}}$) per side, preserving linear lateral resolution while bounding extreme ratios where distant corridors narrow.
\begin{equation}
d_{\mathrm{img}}
= \chi_{\mathrm{img}} \cdot
\operatorname{clip}_{[-4,4]}\!\left(
\frac{a_x-(L+R)/2}{\max(w_{\mathrm{cor}}, \epsilon_{\mathrm{img}})}
\right)
\label{eq:image-path-offset}
\end{equation}
The binary flag $\chi_{\mathrm{img}}$ distinguishes true zero displacement from zero-filled invalid offsets caused by insufficient entity-mask or path-band pixels, or by $w_{\mathrm{cor}}<\epsilon_{\mathrm{img}}$.
Before projection, the first six continuous channels of $\mathbf{g}_{n,t}$ are standardized via $\mathcal{S}(\cdot)$.

\textit{Metric lateral offset:}
$\mathbf{l}_{n,t} = [d_{\mathrm{raw}},\allowbreak \chi_{\mathrm{raw}},\allowbreak d_{\mathrm{comp}},\allowbreak \chi_{\mathrm{comp}}]$ complements $d_{\mathrm{img}}$ with two ground-plane lateral offsets and their binary validity flags. 
Projecting the anchor $(a_x,a_y)$ onto a flat ground plane via static per-city calibration gives metric lateral offsets from the uncompensated ego centerline ($d_{\mathrm{raw}}$) and a drift-compensated, curvature-adapted virtual ego-lane ($d_{\mathrm{comp}}$).

\textit{Vehicle orientation:}
The orientation vector $\boldsymbol{\eta}_{n,t} = [\eta_{\mathrm{same}},\allowbreak \eta_{\mathrm{facing}},\allowbreak \eta_{\mathrm{toward}},\allowbreak \eta_{\mathrm{away}},\allowbreak \chi_{\mathrm{vehicle}}]$ concatenates four ego-relative orientation probabilities (same heading, facing, crossing toward, and crossing away) with $\chi_{\mathrm{vehicle}}\in\{0,1\}$ active only for predicted vehicles. 
A frozen softmax classifier trained offline on \ac{3D} vehicle-yaw annotations predicts these probabilities from mask-pooled \texttt{res4} features $\mathbf{f}^{\mathrm{res4}}_{n,t}$, a six-scalar mask-geometry vector $\mathbf{f}^{\mathrm{geom}}_{n,t}$ (normalized centroid, box size, log area fraction, and log aspect ratio), and a 7-D one-hot encoding of the predicted vehicle class $\hat{c}_{n,t} = \operatorname{argmax}_{c\in\mathcal{C}}\,{\pi}_{n,t,c}$.
\begin{equation}
\mathbf{f}^{\mathrm{ori}}_{n,t}
= \mathbf{f}^{\mathrm{res4}}_{n,t} \oplus \mathbf{f}^{\mathrm{geom}}_{n,t} \oplus \operatorname{onehot}_7(\hat{c}_{n,t}) \in \mathbb{R}^{1037}
\label{eq:orientation-input}
\end{equation}

\textit{Kinematics:}
The reference-anchored vector $\boldsymbol{\kappa}_n = [v_{\mathrm{ego}},\allowbreak \chi^{\mathrm{ego}}_v,\allowbreak \omega_{\mathrm{ego}},\allowbreak \chi^{\mathrm{ego}}_\omega,\allowbreak Z^{\mathrm{st}}_n,\allowbreak \chi^{\mathrm{st}}_n,\allowbreak r_n,\allowbreak \chi^r_n,\allowbreak \widehat{v}_n,\allowbreak \chi^{\mathrm{ent}}_{v,n}]$ encodes proximity and motion dynamics. 
First, reference ego speed $v_{\mathrm{ego}}$ and yaw rate $\omega_{\mathrm{ego}}$ are read from vehicle telemetry, with $\chi^{\mathrm{ego}}_v, \chi^{\mathrm{ego}}_\omega \in \{0,1\}$ flagging finiteness. 
Second, to estimate metric proximity $Z^{\mathrm{st}}_n$ at $t_0$, we erode $M^{\mathrm{ent}}_{n,t_0}$ with a $3\times 3$ kernel to suppress boundary contamination (reverting if fewer than four pixels remain) and take the median positive disparity $\widetilde{d}_n$ inside the mask. Using camera calibration parameters (horizontal focal length $f_x^{\mathrm{px}}$, stereo baseline $b$, and forward camera offset $\delta_{\mathrm{cam}}$), we compute $Z^{\mathrm{st}}_n = \delta_{\mathrm{cam}} + f_x^{\mathrm{px}} b / \widetilde{d}_n$, setting $(Z^{\mathrm{st}}_n, \chi^{\mathrm{st}}_n) = (0,0)$ if valid disparity pixels fail count or coverage thresholds, or if $Z^{\mathrm{st}}_n \notin (0,\infty)$.
Third, the expansion rate $r_n$ captures apparent approach or recession as the ordinary least-squares slope of $\zeta_{n,t} = \log\sqrt{|M^{\mathrm{ent}}_{n,t}|}$ against timestamp $\tau_t$ over $\mathcal{I}_n = \{t : \chi^{\mathrm{assoc}}_{n,t}=1,\; |M^{\mathrm{ent}}_{n,t}|\ge 4\}$ (sample means $\bar{\tau}_n, \bar{\zeta}_n$).
\begin{align}
r_n =
\chi^r_n &\cdot \frac{
\sum_{t\in\mathcal{I}_n}
(\tau_t - \bar{\tau}_n)(\zeta_{n,t} - \bar{\zeta}_n)
}{
\sum_{t\in\mathcal{I}_n}
(\tau_t - \bar{\tau}_n)^2
}
\\
\chi^r_n = \mathbb{I}\bigl[\,\lvert\mathcal{I}_n\rvert \ge 3 &\land t_0 \in \mathcal{I}_n \land {\textstyle\sum_{t\in\mathcal{I}_n}(\tau_t - \bar{\tau}_n)^2} > 10^{-9}\bigr]
\nonumber
\label{eq:kinematic-expansion}
\end{align}
Fourth, under weak-perspective scaling ($|M^{\mathrm{ent}}_{n,t}| \propto D^{-2}$), the range rate $\dot{D}$ of the forward distance $D$ satisfies both $\dot{D} = v_{\mathrm{ent}} - v_{\mathrm{ego}}$ and $r_n \approx -\dot{D}/D$. Approximating $D \approx Z^{\mathrm{st}}_n$ yields the estimated longitudinal entity speed $\widehat{v}_n$.
\begin{equation}
\begin{aligned}
\widehat{v}_n &= v_{\mathrm{ego}} - Z^{\mathrm{st}}_n r_n
\\
\chi^{\mathrm{ent}}_{v,n} = \mathbb{I}[\chi^{\mathrm{ego}}_v = 1 &\land \chi^r_n = 1 \land \chi^{\mathrm{st}}_n = 1 \land |\widehat{v}_n| < \infty]
\end{aligned}
\label{eq:kinematic-own-speed}
\end{equation}
Finally, summing the four independently projected cue groups yields the geometry descriptor.
\begin{equation}
\begin{aligned}
\mathbf{h}^{\mathrm{geo}}_{n,t}
&=
\operatorname{MLP}_{\mathrm{img}}\!\left(
\mathcal{S}(\mathbf{g}_{n,t})
\right)
+
\operatorname{MLP}_{\mathrm{lane}}(\mathbf{l}_{n,t})
\\
&\quad+
\operatorname{MLP}_{\mathrm{orient}}
(\boldsymbol{\eta}_{n,t})
+
\operatorname{MLP}_{\mathrm{kin}}
(\boldsymbol{\kappa}_n)
\end{aligned}
\label{eq:geometry-descriptor}
\end{equation}

\subsubsection{Context Descriptors}
Since forward-facing views lack a visible ego-vehicle segment, we construct a frame-level \textbf{ego-path descriptor} $\mathbf{h}^{\mathrm{path}}_t$ as a visual surrogate for the ego vehicle and its intended trajectory. It pools $\mathbf{F}_t$ over the main-path weights $w^{\mathrm{path}}_t$ and shares across all entities in frame $t$.
\begin{equation}
\mathbf{h}^{\mathrm{path}}_t
= \operatorname{MLP}_{\mathrm{path}}\!\big(\operatorname{LN}_{\mathrm{path}}\!\big(\operatorname{Pool}(\mathbf{F}_t,w^{\mathrm{path}}_t)\big)\big)
\label{eq:context-path-descriptor}
\end{equation}

\subsection{Reference-Anchored Temporal Aggregation}
\label{sec:temporal-agg}

\begin{figure}[!t]
\centering
\definecolor{hsLine}{HTML}{3D4852}% lines and box borders
\definecolor{hsHistFill}{HTML}{EAF0F5}% historical observations
\definecolor{hsHistDraw}{HTML}{6F8494}%
\definecolor{hsRefFill}{HTML}{D2E4F4}% reference and output tokens
\definecolor{hsRefDraw}{HTML}{2E5E89}%
\definecolor{hsMute}{HTML}{8C979F}% excluded slot, frame of the repeated blocks
\begin{tikzpicture}[x=1cm, y=1cm, font=\footnotesize, >=stealth, line cap=round, line join=round,
  hsline/.style={draw=hsLine, line width=0.5pt},
  hsarrow/.style={hsline, ->},
  hsbox/.style={draw=hsLine, line width=0.5pt, rounded corners=1.2pt, inner sep=1.5pt, align=center},
  hshist/.style={hsbox, fill=hsHistFill, draw=hsHistDraw},
  hsref/.style={hsbox, fill=hsRefFill, draw=hsRefDraw, line width=0.8pt},
  hsexcl/.style={hsbox, dashed, draw=hsMute, text=hsMute},
  hsop/.style={hsbox, fill=white},
  hslabel/.style={inner sep=1pt, font=\scriptsize},
]
  % ---- notation ----
  \def\hsD{d}
  \def\hsHist{\mathbf{h}^{\hsD}_{n,t}}
  \def\hsRef{\mathbf{h}^{\hsD}_{n,t_0}}
  \def\hsAvail{\chi^{\mathrm{assoc}}_{n,t}}
  \def\hsHset{\mathcal{H}_{n}}
  \def\hsK{\mathbf{K}^{\hsD}_{n}}
  \def\hsV{\mathbf{V}^{\hsD}_{n}}
  \def\hsBias{\mathbf{b}^{\hsD}_{n}}
  \def\hsState{\mathbf{o}^{\hsD}_{n}}
  \def\hsCorr{\Delta\mathbf{h}^{\hsD}_{n}}
  \def\hsGate{\boldsymbol{\gamma}^{\hsD}_{n}}
  \def\hsOut{\widetilde{\mathbf{h}}^{\hsD}_{n}}
  % ---- frame of the L repeated cross-attention blocks ----
  \draw[draw=hsMute, dashed, line width=0.5pt, rounded corners=2pt] (5.70,1.14) rectangle (7.48,3.80);
  % ---- boxes ----
  \node[hshist, minimum width=1.32cm, minimum height=0.46cm] (s1) at (0.70,4.30) {$\hsHist$};
  \node[hsexcl, minimum width=1.32cm, minimum height=0.46cm] (s2) at (2.36,4.30) {$\hsAvail=0$};
  \node[hshist, minimum width=1.32cm, minimum height=0.46cm] (s3) at (4.02,4.30) {$\hsHist$};
  \node[hsref, minimum width=1.40cm, minimum height=0.46cm] (ref) at (6.50,4.30) {$\hsRef$};
  \node[hsop, minimum width=4.64cm, minimum height=0.72cm] (enc) at (2.36,3.20) {History Encoding\\[1pt]
  $\{\mathbf{k}^{d}_{n,t}\}_{t\in\mathcal{H}_{n}},\ \hsBias$};
  
  \node[hsop, minimum width=1.30cm, minimum height=0.72cm] (mha) at (6.50,3.20) {MHA};
  \node[hsop, minimum width=1.30cm, minimum height=0.44cm] (ffn) at (6.50,1.90) {FFN};
  \node[hsop, minimum width=2.15cm, minimum height=0.56cm] (corr) at (1.50,1.36) {correction\\[-1pt]{\scriptsize MLP, zero-init.}};
  \node[hsop, minimum width=1.30cm, minimum height=0.56cm] (gate) at (4.65,1.36) {gate\\[-1pt]{\scriptsize MLP, $\sigma$}};
  \node[hsref, minimum width=1.40cm, minimum height=0.46cm] (out) at (3.30,0.23) {$\hsOut$};
  % ---- residual additions and elementwise product ----
  \draw[hsline, fill=white, rounded corners=1pt] (6.38,2.36) rectangle (6.62,2.60); % add1
  \draw[hsline] (6.428,2.48) -- (6.572,2.48) (6.50,2.408) -- (6.50,2.552);
  \draw[hsline, fill=white, rounded corners=1pt] (6.38,1.24) rectangle (6.62,1.48); % add2
  \draw[hsline] (6.428,1.36) -- (6.572,1.36) (6.50,1.288) -- (6.50,1.432);
  \draw[hsline, fill=white] (3.30,1.36) circle (0.12); % mul
  \fill[hsLine] (3.30,1.36) circle (0.026);
  \draw[hsline, fill=white, rounded corners=1pt] (3.18,0.66) rectangle (3.42,0.90); % add3
  \draw[hsline] (3.228,0.78) -- (3.372,0.78) (3.30,0.708) -- (3.30,0.852);
  % ---- connections ----
  \draw[hsarrow] (0,4.71) -- (7.78,4.71); % time axis
  \draw[hsarrow] (0.70,4.07) -- (0.70,3.56);
  \draw[hsarrow] (4.02,4.07) -- (4.02,3.56);
  \draw[hsarrow] (1.40,2.52) -- (1.40,2.84);
  \draw[hsarrow] (3.35,2.52) -- (3.35,2.84);
  \draw[hsarrow] (4.68,3.43) -- (5.85,3.43);
  \draw[hsarrow] (4.68,3.20) -- (5.85,3.20);
  \draw[hsarrow] (4.68,2.97) -- (5.85,2.97);
  \draw[hsarrow] (6.50,4.07) -- (6.50,3.56);
  \draw[hsarrow] (6.50,2.84) -- (6.50,2.60);
  \draw[hsarrow] (6.50,2.36) -- (6.50,2.12);
  \draw[hsarrow] (6.50,1.68) -- (6.50,1.48);
  \draw[hsarrow] (6.50,3.71) -- (7.34,3.71) -- (7.34,2.48) -- (6.62,2.48); % attention skip
  \draw[hsarrow] (6.50,2.28) -- (7.34,2.28) -- (7.34,1.36) -- (6.62,1.36); % FFN skip
  \fill[hsLine]  (6.50,2.28) circle (0.032);
  \draw[hsline] (6.38,1.36) -- (5.55,1.36);
  \draw[hsarrow] (5.55,1.36) -- (5.30,1.36);
  \draw[hsarrow] (5.55,1.36) -- (5.55,1.82) -- (1.50,1.82) -- (corr.north);
  \draw[hsarrow] (7.20,4.30) -- (7.74,4.30) -- (7.74,0.78) -- (3.42,0.78); % ref skip from east
  \draw[hsarrow] (4.65,0.78) -- (4.65,1.08);
  \draw[hsarrow] (2.575,1.36) -- (3.18,1.36);
  \draw[hsarrow] (4.00,1.36) -- (3.42,1.36);
  \draw[hsarrow] (3.30,1.24) -- (3.30,0.90);
  \draw[hsarrow] (3.30,0.66) -- (3.30,0.46);
  \fill[hsLine] (0.70,4.71) circle (0.032);
  \fill[hsLine] (2.36,4.71) circle (0.032);
  \fill[hsLine] (4.02,4.71) circle (0.032);
  \fill[hsLine] (6.50,4.71) circle (0.032);
  \fill[hsLine] (6.50,3.71) circle (0.032);
  \fill[hsLine] (6.50,2.24) circle (0.032);
  \fill[hsLine] (5.55,1.36) circle (0.032);
  \fill[hsLine] (4.65,0.78) circle (0.032);
  % ---- labels ----
  \node[hslabel, anchor=south] at (2.36,4.76) {historical frame $t$ ($t<t_0$)};
  \node[hslabel, anchor=south] at (6.50,4.76) {reference frame $t_0$};
  \node[hslabel, anchor=north, text=hsMute] at (2.36,3.99) {excluded};
  \node[hslabel, anchor=north, font=\footnotesize] at (1.40,2.50) {$\mathbf{f}^{\mathrm{time}}_{t}$};
  \node[hslabel, anchor=north, font=\footnotesize] at (3.35,2.50) {$\mathbf{u}_{n,t}$ or $u^{\mathrm{path}}_t$};
  \node[hslabel, anchor=center, fill=white, inner sep=0.4pt] at (5.265,3.43) {key};
  \node[hslabel, anchor=center, fill=white, inner sep=0.4pt] at (5.265,3.20) {value};
  \node[hslabel, anchor=center, fill=white, inner sep=0.4pt] at (5.265,2.97) {bias};
  \node[hslabel, anchor=east] at (6.42,3.94) {query};
  \node[hslabel, anchor=north east, font=\footnotesize] at (7.48,1.10) {$\times L$};
  \node[hslabel, anchor=south] at (5.12,1.85) {$\hsState$};
  \node[hslabel, anchor=south] at (2.88,1.41) {$\hsCorr$};
  \node[hslabel, anchor=south] at (3.71,1.41) {$\hsGate$};
  \node[hslabel, anchor=east] at (3.10,0.78) {only if $\hsHset\neq\varnothing$};
\end{tikzpicture}
\par\vspace{-6pt}
\caption{RATA module refines a reference descriptor by querying valid historical tokens conditioned on time feature and observation quality. A zero-initialized correction and a reference-conditioned vector gate control the residual update (bypassed when history is unavailable). Each head applies an independent RATA instance to every dynamic and context stream.}
\label{fig:history-stream}
\end{figure}
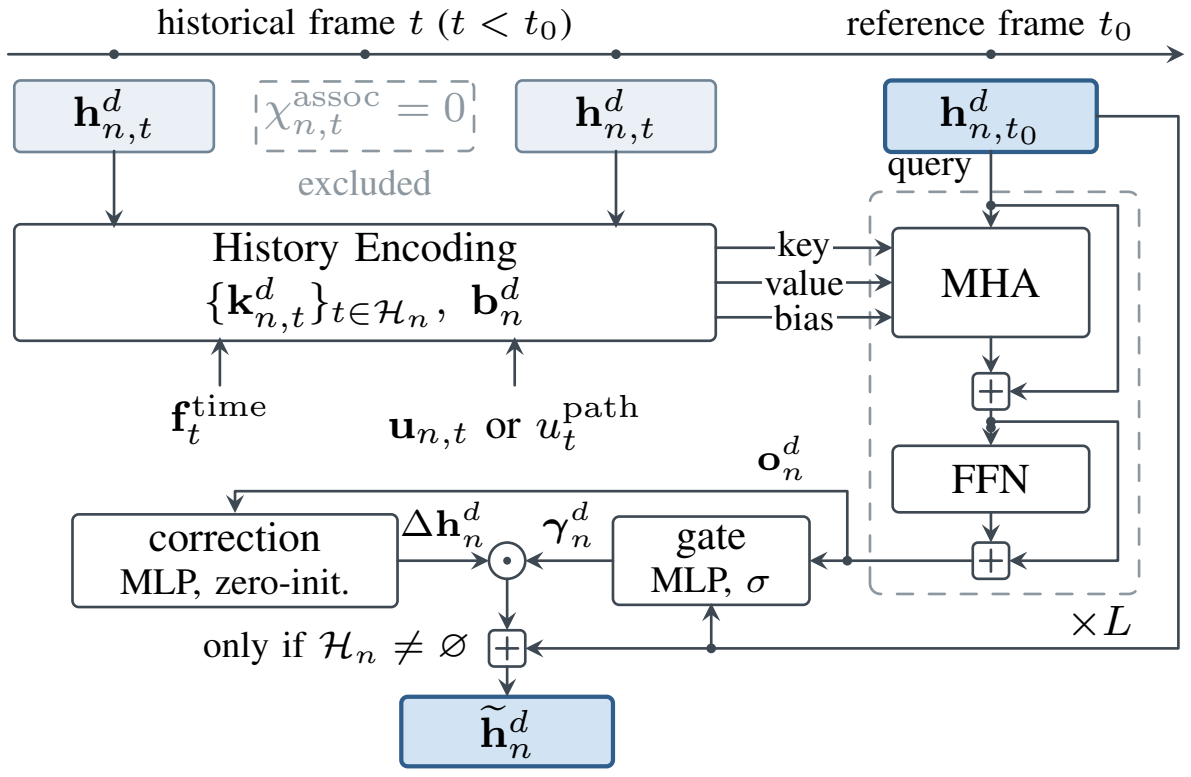

Within each relation-reasoning head $j\in\{\mathrm{mech},\mathrm{sev},\mathrm{side}\}$, a separate \ac{RATA} instance (Fig.~\ref{fig:history-stream}) refines each dynamic descriptor ($d\in\{\mathrm{rgb}$, $\mathrm{geo}$, $\mathrm{inst}\}$) and the context stream ($d=\mathrm{path}$) using valid historical observations.
Suppressing head index $j$ for brevity, we present the formulation for a dynamic stream below.

The reference token $\mathbf{h}^{d}_{n,t_0}$ queries historical tokens conditioned on observation age and quality. 
For $t\in\mathcal{H}_{n}$, the shared key--value representation $\mathbf{k}^{d}_{n,t}$ is defined as follows.
\begin{equation}
\mathbf{k}^{d}_{n,t}
= \operatorname{LN}_{\mathrm{hist}}^{\mathrm{rata}}
(\mathbf{h}^{d}_{n,t})
+ \operatorname{MLP}_{\mathrm{time}}^{\mathrm{rata}}
(\mathbf{f}^{\mathrm{time}}_{t})
+ P_{\mathrm{qual}}^{\mathrm{rata}}(\mathbf{u}_{n,t})
\label{eq:descriptor-conditioned-history}
\end{equation}
Here, $\mathbf{f}^{\mathrm{time}}_{t}=[\operatorname{sgn}(\delta_t)g_t,\,g_t]$, with $g_t=\log(1+|\delta_t|)$, encodes the signed frame offset while compressing large temporal gaps. The quality vector $\mathbf{u}_{n,t}=[\bar{m}_{n,t},\,s^{\mathrm{sem}}_{n,t},\,c^{\mathrm{cls}}_{n,t},\,c^{\mathrm{obj}}_{n,t}]$ captures mean mask confidence, semantic agreement with the reference, semantic-class confidence, and objectness confidence, respectively, and is shared across all dynamic streams per entity.

Using $\{\mathbf{k}^{d}_{n,t}\}_{t\in\mathcal{H}_{n}}$ as fixed keys and values, a stack of $L$ pre-normalized cross-attention and \ac{FFN} blocks with residual connections updates the reference query $\mathbf{h}^{d}_{n,t_0}$ into an attended state $\mathbf{o}^{d}_{n}$. 
A recency bias $b^{\mathrm{rata}}_{n,t}=-\lambda_{\mathrm{rec}}\log(1+|\delta_t|)$ is applied to the attention logits to favor recent observations. 
From $\mathbf{o}^{d}_{n}$, two pre-normalized \ac{MLP} branches predict a residual correction $\Delta\mathbf{h}^{d}_{n}$ and an element-wise sigmoid gate $\boldsymbol{\gamma}^{d}_{n}$. The gate branch operates on the concatenation $[\mathbf{h}^{d}_{n,t_0} \oplus \mathbf{o}^{d}_{n} \oplus (\mathbf{h}^{d}_{n,t_0}-\mathbf{o}^{d}_{n}) \oplus (\mathbf{h}^{d}_{n,t_0}\odot\mathbf{o}^{d}_{n})]$, while the correction branch uses a zero-initialized output projection so refinement initially preserves the reference token. The \ac{RATA} module then yields the refined descriptor $\widetilde{\mathbf{h}}^{d}_{n}$.
\begin{equation}
\begin{aligned}
\Delta\mathbf{h}^{d}_{n}
&= \operatorname{MLP}_{\mathrm{corr}}^{\mathrm{rata}}(\mathbf{o}^{d}_{n}),
% \;
\enspace
\boldsymbol{\gamma}^{d}_{n}
= \sigma\!\big(\operatorname{MLP}_{\mathrm{gate}}^{\mathrm{rata}}(\mathbf{h}^{d}_{n,t_0},\mathbf{o}^{d}_{n})\big) \\
\widetilde{\mathbf{h}}^{d}_{n}
&= \begin{cases}
\mathbf{h}^{d}_{n,t_0} + \boldsymbol{\gamma}^{d}_{n}\odot\Delta\mathbf{h}^{d}_{n}, & \mathcal{H}_{n}\neq\varnothing \\[1pt]
\mathbf{h}^{d}_{n,t_0}, & \mathcal{H}_{n}=\varnothing
\end{cases}
\end{aligned}
\label{eq:descriptor-temporal-update}
\end{equation}

The context stream $\{\mathbf{h}^{\mathrm{path}}_{t}\}$ follows the same procedure over preceding frames ($t<t_0$), replacing $\mathbf{u}_{n,t}$ with a scalar quality $u^{\mathrm{path}}_{t}$ equal to the mean path-mask weight. Its aggregation is computed once per clip and task, and the resulting refined token $\widetilde{\mathbf{h}}^{\mathrm{path}}$ is shared across all entities.

\subsection{Descriptor Interaction and Pair Representation}

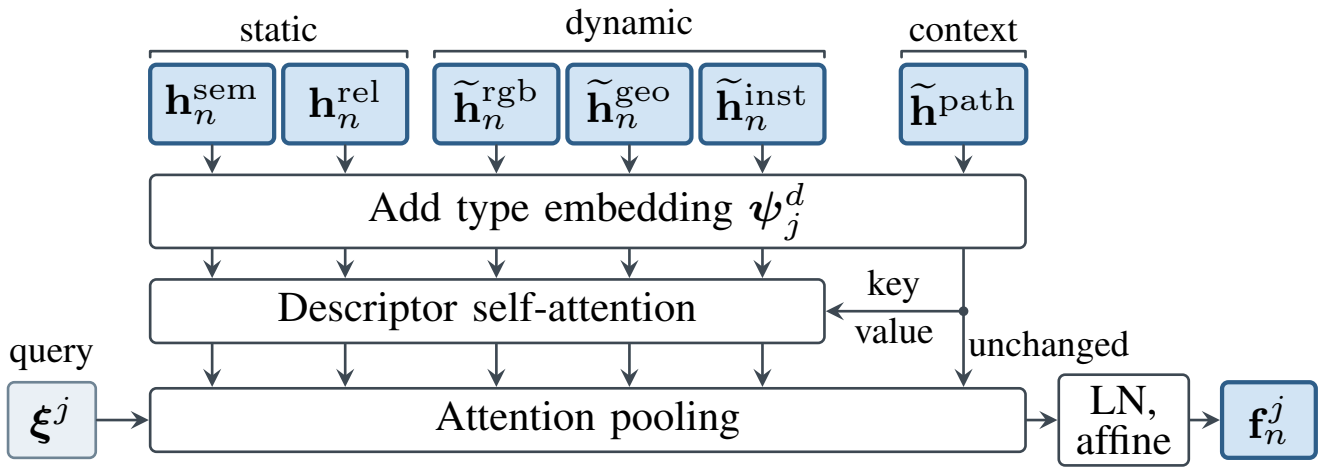
\begin{figure}[!t]
\centering
\definecolor{dpLine}{HTML}{3D4852}% lines and box borders
\definecolor{dpHistFill}{HTML}{EAF0F5}% learned pooling query
\definecolor{dpHistDraw}{HTML}{6F8494}%
\definecolor{dpRefFill}{HTML}{D2E4F4}% descriptor tokens and the task representation
\definecolor{dpRefDraw}{HTML}{2E5E89}%
\definecolor{dpMute}{HTML}{8C979F}% 
  \def\dpTask{j}% task: mech, sev or side
  \def\dpSem{\mathbf{h}^{\mathrm{sem}}_{n}}% static descriptors
  \def\dpRel{\mathbf{h}^{\mathrm{rel}}_{n}}%
  \def\dpRgb{\widetilde{\mathbf{h}}^{\mathrm{rgb}}_{n}}% dynamic descriptors after temporal aggregation
  \def\dpGeo{\widetilde{\mathbf{h}}^{\mathrm{geo}}_{n}}%
  \def\dpInst{\widetilde{\mathbf{h}}^{\mathrm{inst}}_{n}}%
  \def\dpPath{\widetilde{\mathbf{h}}^{\mathrm{path}}}% path context after temporal aggregation, shared by all entities
  \def\dpType{\boldsymbol{\psi}_{\dpTask}^{d}}% learned type embedding of descriptor d
  \def\dpQuery{\boldsymbol{\xi}^{\dpTask}}% learned pooling query, shared by all entities (q indexes candidates)
  \def\dpOut{\mathbf{f}^{\dpTask}_{n}}% task representation passed to the prediction head
\begin{tikzpicture}[x=1cm, y=1cm, font=\footnotesize, >=stealth, line cap=round, line join=round,
  dpline/.style={draw=dpLine, line width=0.5pt},
  dparrow/.style={dpline, ->},
  dpbox/.style={draw=dpLine, line width=0.5pt, rounded corners=1.2pt, inner sep=1.5pt, align=center},
  dphist/.style={dpbox, fill=dpHistFill, draw=dpHistDraw},
  dpref/.style={dpbox, fill=dpRefFill, draw=dpRefDraw, line width=0.8pt},
  dpop/.style={dpbox, fill=white},
  dplabel/.style={inner sep=1pt, font=\scriptsize},
]
  % ---- boxes ----
  \node[dpref, minimum width=0.82cm, minimum height=0.52cm] (sem)  at (1.35,2.39) {$\dpSem$};
  \node[dpref, minimum width=0.82cm, minimum height=0.52cm] (rel)  at (2.23,2.39) {$\dpRel$};
  \node[dpref, minimum width=0.82cm, minimum height=0.52cm] (rgb)  at (3.23,2.39) {$\dpRgb$};
  \node[dpref, minimum width=0.82cm, minimum height=0.52cm] (geo)  at (4.11,2.39) {$\dpGeo$};
  \node[dpref, minimum width=0.82cm, minimum height=0.52cm] (inst) at (4.99,2.39) {$\dpInst$};
  \node[dpref, minimum width=0.82cm, minimum height=0.52cm] (ctx)  at (6.32,2.39) {$\dpPath$};

  \node[dpop, minimum width=5.79cm, minimum height=0.40cm] (type) at (3.835,1.68) {Add type embedding $\dpType$};
  \node[dpop, minimum width=4.46cm, minimum height=0.42cm] (sa)   at (3.17,1.02)  {Descriptor self-attention};
  \node[dpop, minimum width=5.79cm, minimum height=0.42cm] (pool) at (3.835,0.30) {Attention pooling};

  \node[dphist, minimum width=0.58cm, minimum height=0.50cm] (query) at (0.29,0.30) {$\dpQuery$};
  \node[dpop,   minimum width=0.86cm, minimum height=0.60cm] (norm)  at (7.38,0.30) {LN,\\[-1.5pt]affine};
  \node[dpref,  minimum width=0.62cm, minimum height=0.50cm] (out)   at (8.34,0.30) {$\dpOut$};

  % ---- group brackets ----
  \draw[dpline] (0.94,2.70) -- (0.94,2.74) -- (2.64,2.74) -- (2.64,2.70);
  \draw[dpline] (2.82,2.70) -- (2.82,2.74) -- (5.40,2.74) -- (5.40,2.70);
  \draw[dpline] (5.91,2.70) -- (5.91,2.74) -- (6.73,2.74) -- (6.73,2.70);

  % ---- connections (anchored to actual box borders) ----
  \foreach \n in {sem,rel,rgb,geo,inst,ctx} {
    \draw[dparrow] (\n.south) -- (\n.south |- type.north);
  }
  \foreach \x in {1.35,2.23,3.23,4.11,4.99} {
    \draw[dparrow] (\x,0 |- type.south) -- (\x,0 |- sa.north);
    \draw[dparrow] (\x,0 |- sa.south)   -- (\x,0 |- pool.north);
  }
  \draw[dparrow] (6.32,0 |- type.south) -- (6.32,0 |- pool.north); % ctx -> pooling (unchanged)
  \draw[dparrow] (6.32,0 |- sa.east)    -- (sa.east);               % ctx -> self-attention (K/V only)
  \fill[dpLine]  (6.32,0 |- sa.east) circle (0.032);

  \draw[dparrow] (query.east) -- (pool.west);   % query -> pooling
  \draw[dparrow] (pool.east)  -- (norm.west);   % pooling -> LN, affine
  \draw[dparrow] (norm.east)  -- (out.west);    % LN, affine -> output

  % ---- labels ----
  \node[dplabel, anchor=south] at (1.79,2.76) {static};
  \node[dplabel, anchor=south] at (4.11,2.76) {dynamic};
  \node[dplabel, anchor=south] at (6.32,2.76) {context};
  \node[dplabel, anchor=south] at (0.29,0.59) {query};
  \node[dplabel, anchor=south] at (5.86,1.03) {key};
  \node[dplabel, anchor=north] at (5.86,1.02) {value};
  \node[dplabel, anchor=west]  at (6.31,0.78) {unchanged};
\end{tikzpicture}
\par\vspace{-6pt}
\caption{DAP module for entity $n$, head $j \in \{\mathrm{mech},\mathrm{sev},\mathrm{side}\}$ (shown for $\mathrm{mech}$). With $\boldsymbol{\psi}_j^d$, an identity-initialized pre-norm Transformer updates entity tokens using the shared path token solely as key/value. A shared learned query $\boldsymbol{\xi}^j$ then pools valid tokens, followed by LN and an affine map to yield $\mathbf{f}_n^j$.}
\label{fig:descriptor-interaction}
\end{figure}

For each head $j$, the \ac{DAP} module (Fig.~\ref{fig:descriptor-interaction}) first stacks the head-selected static descriptors $\mathbf{h}^{d}_{n}$, the temporally refined dynamic and context descriptors $\widetilde{\mathbf{h}}^{d}_{n}$ then add a learned type embedding $\boldsymbol{\psi}^{d}_{j}$ to each token to identify its stream.
All heads share static ($d=\mathrm{sem}$), dynamic ($d\in\{\mathrm{rgb},\allowbreak\mathrm{geo},\allowbreak\mathrm{inst}\}$), and context ($d=\mathrm{path}$) streams, whereas static $d=\mathrm{rel}$ is used directly in $\mathrm{mech}$, restricted to the correction branch in $\mathrm{sev}$, and omitted from $\mathrm{side}$.

Before pooling, a pre-norm Transformer block updates the entity tokens (as queries, keys, and values) while reading $\widetilde{\mathbf{h}}^{\mathrm{path}}$ solely as keys and values, keeping the shared path context unchanged across entities.
Zero-initializing the attention output projection and final \ac{FFN} layer turns the block into an identity mapping, preserving per-stream representations at initialization and enabling gradual cross-stream fusion.
Finally, a learned task-specific summary query $\boldsymbol{\xi}^{j}$ shared across entities pools the updated entity tokens and $\widetilde{\mathbf{h}}^{\mathrm{path}}$ (in $\mathbf{V}^{j}_{n}$) via attention, followed by \ac{LN} and an affine projection to yield the pair representation $\mathbf{f}^{j}_{n}$. 
In both self-attention and pooling, $\boldsymbol{\chi}^{j}_{n}$ masks unavailable descriptors ($\chi^{d}_{n}=0$), such as $\mathbf{h}^\mathrm{rel}_n$ for training-only rescued entities.
\begin{equation}
\mathbf{f}^{j}_{n}
= P_{\mathrm{pair},j}\!\big(\operatorname{LN}_{\mathrm{pool},j}\!\big(\operatorname{MHA}_{\mathrm{pool},j}(\boldsymbol{\xi}^{j},\, \mathbf{V}^{j}_{n}, \mathbf{V}^{j}_{n};\, \boldsymbol{\chi}^{j}_{n})\!\big)\!\big)
\label{eq:task-pair-descriptor}
\end{equation}

\subsection{Relation Reasoning}

\subsubsection{Effect Mechanism}

To infer how each entity $n$ may affect the ego-vehicle, the mechanism head anchors classification in structured accident-ontology semantics by projecting the task representation into the knowledge-embedding space as $\mathbf{f}'^{\mathrm{mech}}_{n}$ and measuring its alignment with the frozen embeddings $\mathbf{E}^{\mathrm{mech}}$ of eight mechanism prototypes derived from the traffic accident \ac{KG}~\cite{HATS}. The row-wise cosine similarities are modulated by a learned temperature factor $a_{\mathrm{mech}}$ to produce the mechanism logits $\boldsymbol{\ell}^{\mathrm{mech}}_{n}$.
At inference, the head computes the mechanism probability distribution $\boldsymbol{\pi}^{\mathrm{mech}}_{n} = \operatorname{softmax}(\boldsymbol{\ell}^{\mathrm{mech}}_{n})$ and predicts the class $\hat{m}_{n} = \operatorname*{argmax}_{m}\,\ell^{\mathrm{mech}}_{n,m}$.
\begin{equation}
\boldsymbol{\ell}^{\mathrm{mech}}_{n}
= a_{\mathrm{mech}}\cos\!\big(\mathbf{f}'^{\mathrm{mech}}_{n},\, \mathbf{E}^{\mathrm{mech}}\big) \in \mathbb{R}^{8}
% \end{aligned}
\label{eq:mech-logits}
\end{equation}

\subsubsection{Relative Side}

Since the ego-relative positioning is governed primarily by spatiotemporal features aggregated in the task representation $\mathbf{f}^{\mathrm{side}}_{n}$, the side head employs a lightweight projection without auxiliary ontology retrieval.
At inference, it computes the side probability distribution $\boldsymbol{\pi}^{\mathrm{side}}_{n} = \operatorname{softmax}(\boldsymbol{\ell}^{\mathrm{side}}_{n})$ and assigns the side class $\hat{s}_{n} = \operatorname*{argmax}_{s}\,\ell^{\mathrm{side}}_{n,s}$.
\begin{equation}
\boldsymbol{\ell}^{\mathrm{side}}_{n}
= \operatorname{MLP}_{\mathrm{side}}\!\left(
\operatorname{LN}_{\mathrm{side}}(\mathbf{f}^{\mathrm{side}}_{n})
\right)
\in \mathbb{R}^{3}
\label{eq:side-head}
\end{equation}

\subsubsection{Severity Level}

For each entity $n$, the severity head uses \ac{CORN}~\cite{CORN} to output four logits
$\widetilde{\boldsymbol{\ell}}^{\mathrm{sev}}_{n}\in\mathbb{R}^{4}$ that parameterize four sequential ordinal thresholds rather than class scores, distinguishing five ordinal
levels, including
\textit{irrelevant} ($y=0$),
\textit{relevant but not critical} ($y=1$), \textit{informative} ($y=2$), \textit{cautionary} ($y=3$) and \textit{imminent} ($y=4$).
The severity logits $\widetilde{\boldsymbol{\ell}}^{\mathrm{sev}}_{n}$ sum the base logits $\boldsymbol{\ell}^{\mathrm{sev}}_{n}$ and a late residual correction $\Delta\boldsymbol{\ell}^{\mathrm{sev}}_{n}$ guided by the detached \ac{ERES} probability $p_{n}$ (applied only for $n\in\mathcal{N}^{\mathrm{keep}}$).

The base branch fuses the task representation $\mathbf{f}^{\mathrm{sev}}_{n}$ with the aggregated ontology embedding $\boldsymbol{\varrho}^{\mathrm{sev}}_{n}$ to ground severity estimation in structured domain knowledge.
\begin{equation}
\boldsymbol{\ell}^{\mathrm{sev}}_{n}
= P_{\mathrm{base},2}^{\mathrm{sev}}\!\big(\phi_{\mathrm{GELU}}\!\big(
\operatorname{LN}_{\mathrm{base}}^{\mathrm{sev}}\!(
P_{\mathrm{base},1}^{\mathrm{sev}}(\mathbf{f}^{\mathrm{sev}}_{n}\oplus\boldsymbol{\varrho}^{\mathrm{sev}}_{n})
)\!\big)\!\big)
\label{eq:severity-base-logits}
\end{equation}
For each of the seven severity-related ontology groups ($g\in\mathcal{G}$), we retrieve and aggregate group-specific information by attending to the frozen knowledge embeddings $\mathbf{E}^{\mathrm{sev}}_{g}$ with $\mathbf{f}^{\mathrm{sev}}_{n}$ as the query.
The attention parameters are shared across groups, whereas the layers $\operatorname{LN}_{g}^{\mathrm{sev}}$ and $P_{g}^{\mathrm{sev}}$ are group-specific. 
\begin{align}
\boldsymbol{\varrho}^{\mathrm{sev}}_{n,g}
= \phi_{\mathrm{GELU}}\!\big(P_{g}^{\mathrm{sev}}&\!\big(\operatorname{LN}_{g}^{\mathrm{sev}}\!(\operatorname{MHA}_{\mathrm{kg}}^{\mathrm{sev}}(\mathbf{f}^{\mathrm{sev}}_{n},\, \mathbf{E}^{\mathrm{sev}}_{g},\, \mathbf{E}^{\mathrm{sev}}_{g})
)\big)\big) \notag \\
\boldsymbol{\varrho}^{\mathrm{sev}}_{n} &= \operatorname{LN}_{\mathrm{kg}}^{\mathrm{sev}}({\textstyle\bigoplus_{g\in\mathcal{G}} \boldsymbol{\varrho}^{\mathrm{sev}}_{n,g}})
\label{eq:severity-knowledge-retrieval}
\end{align}

Meanwhile, the correction branch produces $\Delta\boldsymbol{\ell}^{\mathrm{sev}}_{n}$ (only for $n\in\mathcal{N}^{\mathrm{keep}}$) by conditioning $\mathbf{f}^{\mathrm{sev}}_{n}$ on detached $p_{n}$, with its final layer zero-initialized to preserve the base logits at the start.
\begin{equation}
\Delta\boldsymbol{\ell}^{\mathrm{sev}}_{n}
= \operatorname{MLP}_{\mathrm{corr}}^{\mathrm{sev}}\!\big(
\operatorname{LN}_{\mathrm{corr}}^{\mathrm{sev}}(\mathbf{f}^{\mathrm{sev}}_{n}\oplus\operatorname{sg}(p_{n}))
\big)
\label{eq:severity-relevance-correction}
\end{equation}

To decode $\widetilde{\boldsymbol{\ell}}^{\mathrm{sev}}_{n}$ into class probabilities, each logit $\tilde{\ell}^{\mathrm{sev}}_{n,\theta}$ ($\theta\in\{1,2,3,4\}$) passes through a sigmoid to yield $\beta_{n,\theta}=\Pr(y_n\ge\theta \mid y_n\ge\theta-1)$, the conditional probability of reaching at least level $\theta$ given that level $\theta-1$ is reached.
Accordingly, $\beta_{n,1}=\Pr(y_{n}\ge 1)$ captures relevance, whereas $\beta_{n,2},\ldots,\beta_{n,4}$ model conditional progression in prominence. Taking their running products yields the cumulative probabilities $C_{n,\theta}=\Pr(y_{n}\ge\theta)=\prod_{i=1}^{\theta}\beta_{n,i}$ ($\theta\in\{1,2,3,4\}$), which satisfy $C_{n,1}\ge\cdots\ge C_{n,4}$ by construction.
Extending the cumulative probabilities to the natural bounds $C_{n,0}=\Pr(y_{n}\ge 0)=1$ and $C_{n,5}=\Pr(y_{n}\ge 5)=0$, 
each level probability $\nu_{n,y}$ ($y\in\{0,\ldots,4\}$) is obtained by differencing adjacent cumulative thresholds ($\Pr(y_{n}=y)=C_{n,y}-C_{n,y+1}$).
These five probabilities are non-negative and sum to one.

At inference, entities discarded by \ac{ERES} ($n \notin \mathcal{N}^{\mathrm{keep}}$) receive $\hat{y}_{n}=0$, whereas each retained entity ($n\in\mathcal{N}^{\mathrm{keep}}$) uses two-stage decoding.
We first threshold $C_{n,1}=\beta_{n,1}=\sum_{y=1}^{4}\nu_{n,y}$ for relevance, then select among levels $1$--$4$.
\begin{equation}
\hat{y}_{n} = \mathbb{I}[C_{n,1}\ge 0.5]\,{\textstyle\operatorname*{argmax}_{y\in\{1,2,3,4\}}\,\nu_{n,y}}
\label{eq:severity-decision}
\end{equation}
Decoupling the binary relevance gate from fine-grained level selection prevents probability spread across levels $1$--$4$ from yielding $\hat{y}_{n}=0$ when $C_{n,1}\ge 0.5$ yet every $\nu_{n,y}$ ($y\in\{1,2,3,4\}$) falls below $\nu_{n,0}$, ensuring that the chosen level depends solely on their relative probabilities.

\subsection{Clip-level Risk Assessment}
\label{sec:risk-head}

To examine whether ego-centric entity-level relations encode transferable driving-risk cues beyond the source domain, we extend \ac{T-HATS} to binary risk assessment on target datasets annotated only at the clip level.
Given a clip $\mathcal{U}$, the objective is to predict $y_{\mathcal{U}}^{\mathrm{risk}} \in \{0,1\}$, where $1$ denotes risky and $0$ for safe.
Without \ac{GT} segmentation labels for direct supervision, \ac{T-HATS} remains frozen while a lightweight risk head is trained to aggregate entity-level features and predictions across $\mathcal{U}$.
Under domain shift, the original \ac{R50} backbone degrades and frequently leaves nearby entities unsegmented. We therefore adopt the {\small Swin-L}-based variant.
Since monocular risk datasets lack stereo disparity and sensor calibration, the geometry descriptor is reduced to image-plane localization.

\subsubsection{Risk Indicator}
Built upon the frozen \ac{T-HATS}, the risk head represents each inference window $u$ of clip $\mathcal{U}$ through projected entity tokens $\mathbf f^{\mathrm{ent}}_{u,n}$ and a scene-level count token $\mathbf f^{\mathrm{cnt}}_u$.
For each retained entity $n \in \mathcal{N}_u^{\mathrm{keep}}$, the entity token combines relevance, severity, mechanism, side, semantic, and standardized image-plane geometry evidence.
\begin{align}
\mathbf{f}^{\mathrm{ent}}_{u,n}
= \operatorname{MLP}^{\mathrm{risk}}_{\mathrm{ent}}\bigl(
  &[p_{u,n,1}, C_{u,n,1}]
  \oplus \mathbf{C}_{u,n}
  \oplus \boldsymbol{\nu}_{u,n}
  \oplus \boldsymbol{\pi}^{\mathrm{mech}}_{u,n}
  \nonumber \\
  &
  \oplus \boldsymbol{\pi}^{\mathrm{side}}_{u,n}
  \oplus \operatorname{onehot}(\hat{c}_{u,n})
  \oplus \overline{\mathbf{g}}_{u,n}
\bigr)
\label{eq:risk-entity-input}
\end{align}
To complement individual entity evidence, the count token summarizes the entity count and mechanism distribution across cumulative severity thresholds $\theta \in \{1,\ldots,4\}$.
\begin{align}
\mathbf{c}_u^{\mathrm{cnt}}
&= \bigl[\log(\mathbf{1}_8 {+}{\textstyle\sum_{n}} C_{u,n,\theta}\boldsymbol{\pi}_{u,n}^{\mathrm{mech}})\bigr]_{\theta=1}^{4}\oplus \log(1{+}|\mathcal{N}_u^{\mathrm{keep}}|)\notag\\
\mathbf{f}_u^{\mathrm{cnt}}
&= P^{\mathrm{risk}}_{\mathrm{cnt}}(\mathbf{c}_u^{\mathrm{cnt}})
\label{eq:risk-count-summary}
\end{align}
Evidence tokens are then stacked into $\mathbf{h}_u^{\mathrm{risk}} = \bigl[\{\mathbf{f}^{\mathrm{ent}}_{u,n}\}_{n\in\mathcal{N}_u^{\mathrm{keep}}},\allowbreak\, \mathbf{f}^{\mathrm{cnt}}_u\bigr]$, where $\mathbf{f}^{\mathrm{cnt}}_u$ ensures a non-empty sequence when no entity is retained.
A pre-normalized encoder block with residual sublayers (multi-head self-attention and a \acs{ReLU} \ac{FFN}) models token interactions in $\mathbf{h}_u^{\mathrm{risk}}$.
Layer-normalized learned-query attention pooling then condenses these tokens. We concatenate the pooled output with the unmixed summary $\mathbf{c}_u^{\mathrm{cnt}}$ and apply a \acs{GELU} projection to yield the observation representation $\tilde{\mathbf{h}}_u^{\mathrm{risk}}$.

\subsubsection{Temporal Aggregation and Prediction}
Each $\tilde{\mathbf{h}}_u^{\mathrm{risk}}$ is augmented with a sinusoidal \ac{PE} of its normalized clip position $\delta_u$, yielding the observation state $\mathbf{o}_u^{\mathrm{risk}}$.
Learned attention weights then aggregate these states for the clip-level decision.
\begin{align}
\mathbf{o}_u^{\mathrm{risk}}
&= \tilde{\mathbf{h}}_u^{\mathrm{risk}}
   + P_{\mathrm{time}}^{\mathrm{risk}}\!\bigl(\operatorname{PE}^{\mathrm{risk}}(\delta_u)\bigr),
   \quad a_u^{\mathrm{risk}} = P_{\mathrm{score}}^{\mathrm{risk}}(\mathbf{o}_u^{\mathrm{risk}}), \notag\\
p_{\mathcal{U}}^{\mathrm{risk}}
&= \sigma\!\Bigl(P_{\mathrm{out}}^{\mathrm{risk}}\!\bigl(
   {\textstyle\sum_{u=1}^{|\mathcal{U}|}}
   [\operatorname{softmax}(\mathbf{a}^{\mathrm{risk}})]_u\,\mathbf{o}_u^{\mathrm{risk}}
   \bigr)\!\Bigr)
\label{eq:risk-temporal-prediction}
\end{align}

\section{Experiments}

\subsection{Datasets}
\subsubsection{Entity-level Reasoning Datasets}

We build entity-level relation reasoning on \textbf{\small Cityscapes}~\cite{Cityscapes}, which provides 30-frame urban driving clips with frame-wise timestamps and ego-vehicle odometry. At each reference frame $t_0$ (the 20th frame of each clip), the dataset further supplies panoptic segmentation annotations, stereo disparity maps, camera calibration, and \ac{3D} vehicle-yaw labels~\cite{Cityscapes3D}.
Below, we detail how we curate and annotate a subset of this dataset.

\textbf{Dataset Statistics.}
We select seven cities from the official training split and exclude clips with non-chronological frame ordering, missing annotations, or erroneous annotations, retaining 1,000 clips for training.
We partition the official validation split by city, using the 267 Frankfurt clips for validation and reserving 59 Lindau and 174 M\"unster clips as a held-out test set.
Our entity-level ego-centric relation annotations cover 37,528 retained segments, each corresponding to a reference entity $n$. 
Each entity receives one of five ordinal severity levels $y_n \in \{0,\ldots,4\}$, and the 19,320 relevant entities ($y_n \geq 1$) further receive an effect-mechanism label $m_n \in \{0,\ldots,7\}$ and a relative-side label $s_n \in \{0,\ldots,2\}$. 
Road and `crowd' segments are excluded since road provides the ego path, which serves as the surrogate ego-vehicle subject in each relation triplet, whereas `crowd' merges multiple thing-class entities that may hold distinct attributes.
Table~\ref{tab:dataset_statistics} summarizes per-split dataset statistics and relation attribute distributions.

\begin{table}[!t]
\centering
\caption{Dataset Splits and Relevant-Entity Relation Distributions}
\label{tab:dataset_statistics}
\vspace{-6pt}
\scriptsize
\setlength{\tabcolsep}{1.5pt}
\setlength{\aboverulesep}{1.2pt}
\setlength{\belowrulesep}{1.2pt}
\renewcommand{\arraystretch}{0.94}
\begin{tabular*}{\linewidth}{@{\extracolsep{\fill}}c@{\hspace{4pt}}lrrr@{}}
\toprule
& \textbf{Measure / Attribute} & \textbf{Training} & \textbf{Validation} & \textbf{Test} \\
\midrule
\multirow{3}{*}{\rotatebox[origin=c]{90}{\textbf{Split}}}
& Images (cities) & 1,000 (7) & 267 (1) & 233 (2) \\
& Annotated segments & 23,637 & 7,946 & 5,945 \\
& Relevant (\% of annotated) & 12,397 (52.4\%) & 3,806 (47.9\%) & 3,117 (52.4\%) \\
\midrule
\multirow{4}{*}{\rotatebox[origin=c]{90}{\textbf{Severity}}}
& Relevant but non-critical & 4,677 (37.7\%) & 1,458 (38.3\%) & 1,147 (36.8\%) \\
& Informational & 4,571 (36.9\%) & 1,376 (36.2\%) & 1,190 (38.2\%) \\
& Cautionary & 2,013 (16.2\%) & 684 (18.0\%) & 528 (16.9\%) \\
& Imminent & 1,136 (9.2\%) & 288 (7.6\%) & 252 (8.1\%) \\
\midrule
\multirow{3}{*}{\rotatebox[origin=c]{90}{\textbf{Side}}}
& Left & 2,968 (23.9\%) & 900 (23.6\%) & 844 (27.1\%) \\
& Front & 5,181 (41.8\%) & 1,644 (43.2\%) & 1,332 (42.7\%) \\
& Right & 4,248 (34.3\%) & 1,262 (33.2\%) & 941 (30.2\%) \\
\midrule
\multirow{8}{*}{\rotatebox[origin=c]{90}{\textbf{Mechanism}}}
& Control & 1,411 (11.4\%) & 442 (11.6\%) & 283 (9.1\%) \\
& Edge proximity & 5,438 (43.9\%) & 1,414 (37.2\%) & 1,207 (38.7\%) \\
& Fixed object near the edge & 581 (4.7\%) & 124 (3.3\%) & 174 (5.6\%) \\
& Head-on & 663 (5.3\%) & 190 (5.0\%) & 284 (9.1\%) \\
& Intersection & 614 (5.0\%) & 162 (4.3\%) & 76 (2.4\%) \\
& Rear-end & 984 (7.9\%) & 275 (7.2\%) & 289 (9.3\%) \\
& Sideswipe & 1,817 (14.7\%) & 673 (17.7\%) & 506 (16.2\%) \\
& Cross-traffic conflict & 889 (7.2\%) & 526 (13.8\%) & 298 (9.6\%) \\
\bottomrule
\end{tabular*}
\end{table}

\begin{figure}[!t]
    \centering
    \includegraphics[width=\columnwidth]{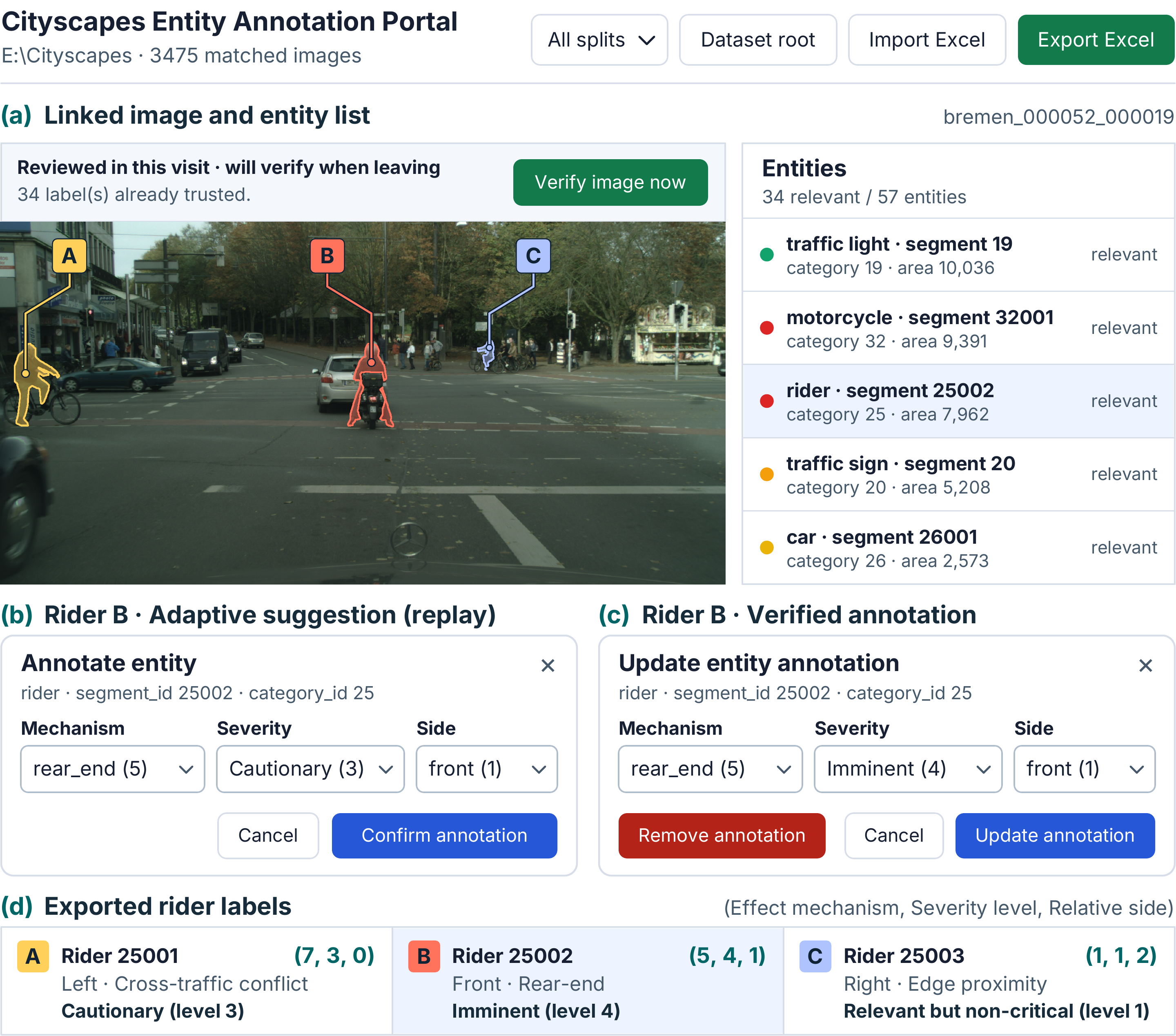}
    \par\vspace{-6pt}
    \caption{Overview of our annotation portal illustrated on Cityscapes reference frame \texttt{bremen\_\allowbreak 000052\_\allowbreak 000019}. (a)~Linked panoptic image and entity list showing highlighted \texttt{rider} instances (A--C), trusted labels, and image-level verification status. (b)~Adaptive suggestion (replay) dialog for Rider~B (segment~25002) with pre-populated attributes. (c)~Verified annotation dialog after updating the severity level from \textit{cautionary} to \textit{imminent}. (d)~Exported structured labels for Riders~A--C, in the format of tuples $(m_n,y_n,s_n)$.}
    \label{fig:annotation_portal}
\end{figure}
\textbf{Annotation Portal.}
We developed an interactive web portal for annotation, adaptive suggestions, review, verification, import, and export. It takes a user-specified dataset path and pairs each {\small RGB} reference image with \ac{GT} panoptic annotations.
Annotators first review the reference and preceding frames to identify ego-relevant entities and assess their interactions.
Attribute suggestions (Fig.~\ref{fig:annotation_portal}(b)) appear only after clicking the image region or list entry (Fig.~\ref{fig:annotation_portal}(a)) to explicitly select the corresponding entity as relevant. Annotators then adjust the suggestions as needed and confirm the final labels. Existing annotations can also be reviewed, updated, or removed (Fig.~\ref{fig:annotation_portal}(c)).
The portal uses an adaptive $k$-nearest-neighbor algorithm ($k \le 21$), independent of \ac{T-HATS}, to compare the selected segment against previously verified examples by semantic category, normalized bounding-box geometry, and mask area. Each attribute is suggested independently by the highest distance-weighted vote, with suggestions updating continuously as verified examples accumulate.
All annotation actions are logged with timestamps, and image-level verification is tracked separately.
During export of verified images, annotated entities retain their assigned attributes, while unannotated non-ignored entities receive the \textit{irrelevant} severity level. Effect mechanism and relative side remain undefined for ignored and \textit{irrelevant} segments.
Additionally, the import function accepts external annotations without overwriting saved labels, leaving the corresponding images unverified.

\textbf{Label Construction.}
Each ego-relevant entity is labeled by assessing how it could affect ego-vehicle travel (\textit{effect mechanism}), how urgently it warrants attention (\textit{severity level}), and where the interaction would occur relative to the ego vehicle (\textit{relative side}). Fig.~\ref{fig:annotation_portal}(d) illustrates the resulting three attributes for three exported \texttt{rider} instances. Adaptive suggestions promote consistent labeling of entities with the same semantic category across comparable scenarios, while periodic annotation reviews mitigate drift over time.

\subsubsection{Clip-Level Risk Datasets}

We benchmark risk assessment on two binary-labeled lane-change datasets~\cite{9423525}, {\small CARLA}-generated \textbf{\small Syn-1043} and real-world \textbf{\small Honda-571}. 
We adopt 10 repeated holdout splits~\cite{9423525,roadscene2vec}.
\textit{Protocol~A} applies risk-stratified random splitting to both datasets, whereas \textit{Protocol~B} groups Honda-571 by source drive to prevent cross-partition leakage.
Each split holds out 30\% for testing and 15\% of the remainder for validation, yielding 342/60/172 (59/10/30 risky) Honda-571 and 622/109/313 (87/15/44 risky) syn-1043 clips.

\subsection{Experimental Setup}

\subsubsection{Training Losses}

During an initial warm-up stage, we fine-tune \ac{PS} using the loss formulation in~\cite{mask2former} and supervise \ac{ERES} for a stable initialization. Thereafter, we freeze \ac{PS} and use AdamW to optimize the loss-balanced objective.
\begin{equation}
\mathcal{L}_{\mathrm{T\text{-}HATS}} = \lambda_{\mathrm{eres}}\mathcal{L}_{\mathrm{eres}} + {\textstyle\sum_{j\in\{\mathrm{mech},\mathrm{sev},\mathrm{side}\}} \lambda_j \mathcal{L}_j}
\label{eq:exp-thats-loss}
\end{equation}
Over all \ac{ERES}-retained and training-only rescued entities with valid severity labels, the severity head applies the conditional \ac{BCE} loss of \ac{CORN}~\cite{CORN} to the predicted probabilities $\beta_{n,\theta}$ with targets $z_{n,\theta}=\mathbb{I}[y_n\ge\theta]$, summing the masked terms ($y_n\ge\theta-1$) across $\theta\in\{1,2,3,4\}$ per entity and averaging over these entities.
Separate frequency-balanced softmax focal losses supervise \ac{ERES} on all eligible reference-frame entities for binary relevance ($\mathbb{I}[y_n\ge 1]$), and the mechanism and side heads on the relevant subset ($y_n\ge 1$) of retained and training-only rescued entities.
Separately, the risk head is trained with a batch-averaged weighted \ac{BCE} loss that assigns the training-split safe-to-risky ratio to positive (risky) clips and unit weight to negative clips.

\subsubsection{Temporal Sampling}
\label{sec:temporal-sampling}

From each \textit{Cityscapes} clip (with $t_0$ at the $20$-th frame), we construct input sequences ending at $t_0$ with identical reference-frame supervision. Our final \ac{T-HATS} design adopts \textit{sparse-5} (5s), drawing five frames from $t_{-19}$ to $t_0$ ($K_{\mathrm{t}}=5$) to capture broader historical context. For a supplementary analysis of the temporal span and frame spacing, we also evaluate \textit{consecutive-5} (5c), which takes the five consecutive frames from $t_{-4}$ to $t_0$ ($K_{\mathrm{t}}=5$), and \textit{reference-only}, which uses $t_0$ alone ($K_{\mathrm{t}}=1$).

For risk datasets, which lack designated reference frames, every selected frame serves as one, including all released images of \textit{Honda-571} and every second frame of \textit{syn-1043}.
With $K_{\mathrm{t}}=5$, windows centered at nearby frames would overlap, placing each frame in up to five observations.
We therefore apply the frozen \ac{T-HATS}~(5s) model independently to each frame ($K_{\mathrm{t}}=1$), ensuring that every frame enters exactly one observation and leaving temporal integration to the risk head.
Varying frame rates and durations yield different frame counts within and across datasets.
We therefore sample each clip at $16$ evenly spaced positions (the median of Honda-571), selecting the nearest frame at each position.
This preserves temporal order and full temporal span while removing frame count as a direct clip-length cue, which alone separates risky from safe clips on syn-1043, yielding {\small AUC} 0.76.
 
\subsection{Tasks and Metrics}

\subsubsection{Classification}

Relevance classification determines whether each reference entity $n$ is relevant to the ego vehicle ($y_n \ge 1$). Prominence classification further identifies prominent entities ($y_n \ge 2$) among \ac{GT}-relevant entities.
We report five metrics for each task.
\Ac{P}, \ac{R}, and \ac{F1} summarize the correctness, recovery, and balance of positive predictions. \Ac{AUC} evaluates threshold-independent discriminative performance. \Ac{MAE} measures hard binary error.

\subsubsection{\ac{HP}}

It evaluates how effectively a model prioritizes traffic entities by their criticality to the ego vehicle \cite{CFHP}. 
Since multiple entities may share the same level of criticality, we directly adopt five ordinal severity levels as ranking (allowing ties), rather than requiring a unique rank to each entity. 
Across cutoffs $K \in \{1, 3, 5, 10\}$ and the full list (@all), \ac{MAPK} measures ranking quality at each severity-level boundary, while \ac{MRRK} captures how early an entity of the highest severity level appears, and \ac{NDCGK} evaluates how closely the top-$K$ predictions align with the ideal severity order.

\subsubsection{\ac{SGDet}}

As a benchmark subtask of \ac{SGG}, \ac{SGDet} jointly localizes and classifies entities while predicting relationships between entity pairs in a given image \cite{xu2017scene}.
To enable evaluation on this task, we combine the mechanism, side, and severity of each entity into a single ego--entity predicate, defining a label space of $1$ \textit{irrelevant} relation and $96$ relevant relations (e.g., \textit{head\_on-front-imminent}).
Under this formulation, a relevant relation is counted as correct only when the entity has an accepted correspondence, the predicted mechanism, side, and severity are all correct, and the corresponding candidate appears within the top-$K$ list.
Since \acs{RK} is dominated by frequent relations (e.g., \textit{irrelevant}), we also report \acs{mRK} following~\cite{yang2022psg} to evaluate performance uniformly across predicate classes. 
Both metrics are evaluated at $K\in\{20,30,50\}$ over all $97$ classes and over the $96$ relevant classes (excluding \textit{irrelevant}), with \acs{mRK} averaged over only the $81$ and $80$ classes observed in the test split, respectively.

\subsubsection{Relation Prediction}

For \ac{GT}-relevant entities ($y_n\geq1$), we evaluate the predicted effect mechanism $\hat{m}_n$, severity level $\hat{y}_n$, and relative side $\hat{s}_n$ against $m_n$, $y_n$, and $s_n$.
For each attribute, \acs{RK} measures the fraction of entities whose label appears among the top-$K$ predictions, while \acs{mRK} macro-averages \acs{RK} over the \ac{GT} classes present in the evaluation set.
We also report \ac{AP} and \ac{F1} to summarize the \ac{P}--\ac{R} trade-off and penalize incorrect entity outputs.

\subsubsection{Clip-level Risk Assessment}

This task classifies each clip as safe (negative) or risky (positive). 
Alongside \ac{F1}, \ac{AUC}, and \ac{AP}, we also report \ac{MCC} to measure the balanced agreement between the flagged clips and the truly risky clips across all four confusion-matrix outcomes.

\subsection{Results and Discussions}

Tables~\ref{tab:relevance-prominence}--\ref{tab:relation-prediction} report results as mean~$\pm$~\ac{SD} across three random seeds, with boldface marking the best score per category and metric (excluding $\dagger$-marked rows).
The $K_{\mathrm{t}}$ entries denote the input-frame count and sampling configuration defined in Sec.~\ref{sec:temporal-sampling}, including \textit{sparse-5} (5s), \textit{consecutive-5} (5c), and \textit{reference-only} (1).
The symbol $\dagger$ marks the same \ac{T-HATS}~(5s) model (from the preceding row) evaluated after filtering out entities lacking valid segmentation, whereas all other evaluations retain segmentation failures.

We compare the final \ac{T-HATS} design (5\,s) against its other temporal variants, \acs{HATS}~\cite{HATS}, and baseline \ac{PSG} models ({Motifs}~\cite{Motifs}, {\small VCTree}~\cite{vctree}, and {\small PSGTR}~\cite{yang2022psg}) across \textit{relevance classification} (Table~\ref{tab:relevance-prominence}~(A)), \textit{prominence classification} (Table~\ref{tab:relevance-prominence}~(B)), \textit{\ac{HP}} (Table~\ref{tab:hazard-prioritization}), and \textit{\ac{SGDet}} (Table~\ref{tab:sgdet}).
Table~\ref{tab:relation-prediction} presents \textit{relation prediction} results, comparing \ac{T-HATS} (including its temporal configurations) with \acs{HATS}~\cite{HATS}.
We further report \textit{risk assessment} results (Table~\ref{tab:honda571-risk}) alongside baselines following the naming convention in~\cite{roadscene2vec}: {\small CNN}+{\small LSTM}~\cite{CNNrisky}, as well as {\small MRGCN} and {\small MRGIN}~\cite{roadscene2vec}.
To ensure matched comparisons, Tables~\ref{tab:relevance-prominence}--\ref{tab:sgdet} evaluate all methods on the same 215 test images where all \ac{PSG} baselines have valid predictions.
Experiments excluding \ac{PSG} baselines use their respective full test sets.

\subsubsection{Relevance}

\begin{table*}[!t]
  \caption{Relevance Classification and Prominence Classification (Mean $\pm$ SD)}
  \label{tab:relevance-prominence}
  \vspace{-6pt}
  \centering
  \scriptsize
  \setlength{\tabcolsep}{2pt}
  \renewcommand{\arraystretch}{1.0}

  \newcommand{\classScore}[2]{\textmd{#1\,\(\pm\)\,#2}}
  \newcommand{\classBest}[2]{\classScore{\textbf{#1}}{#2}}

  \begin{tabular*}{\textwidth}{@{}@{\extracolsep{\fill}}llc*{10}{c}@{}}
    \toprule
    & & & \multicolumn{5}{c}{\textbf{(A) Relevance Classification}}
        & \multicolumn{5}{c@{}}{\textbf{(B) Prominence Classification}} \\
    \cmidrule(lr){4-8}\cmidrule(l){9-13}
    \addlinespace[-1.5pt]
    Group & Method & \(K_{\mathrm{t}}\)
      & Precision (\%) & Recall (\%) & F1 (\%) & AUC (\%) & MAE\(\,\downarrow\)
      & Precision (\%) & Recall (\%) & F1 (\%) & AUC (\%) & MAE\(\,\downarrow\) \\
    \addlinespace[-1.5pt]
    \midrule
    \multirow{3}{*}{\shortstack[l]{PSG\\baselines}}
      & Motifs~\cite{Motifs} & 1
        & \classScore{90.2}{0.6} & \classScore{60.8}{0.4} & \classScore{72.6}{0.5} & \classScore{77.8}{0.2} & \classScore{0.241}{0.004}
        & \classScore{88.5}{1.2} & \classScore{62.7}{0.6} & \classScore{73.4}{0.7} & \classScore{77.2}{0.3} & \classScore{0.287}{0.008} \\
      & VCTree~\cite{vctree} & 1
        & \classScore{90.6}{0.7} & \classScore{60.8}{0.2} & \classScore{72.8}{0.3} & \classScore{77.9}{0.1} & \classScore{0.240}{0.003}
        & \classScore{89.9}{0.4} & \classScore{62.9}{0.4} & \classScore{74.0}{0.3} & \classScore{77.4}{0.2} & \classScore{0.279}{0.003} \\
      & PSGTR~\cite{yang2022psg} & 1
        & \classScore{93.8}{0.3} & \classScore{42.1}{1.0} & \classScore{58.1}{1.0} & \classScore{65.0}{0.7} & \classScore{0.319}{0.005}
        & \classScore{94.1}{0.3} & \classScore{49.0}{0.8} & \classScore{64.4}{0.7} & \classScore{69.7}{0.3} & \classScore{0.342}{0.004} \\
    \midrule
    \multirow{5}{*}{\shortstack[l]{HATS\\family}}
      & HATS~\cite{HATS} & 1
        & \classBest{94.1}{0.1} & \classScore{86.7}{0.0} & \classScore{90.3}{0.0} & \classBest{92.8}{0.0} & \classScore{0.098}{0.000}
        & \classScore{91.5}{2.3} & \classScore{77.8}{2.3} & \classScore{84.1}{0.4} & \classScore{88.5}{0.4} & \classScore{0.186}{0.002} \\
      & T-HATS & 1
        & \classScore{92.9}{0.9} & \classScore{87.2}{0.1} & \classScore{89.9}{0.4} & \classScore{90.9}{0.7} & \classScore{0.103}{0.005}
        & \classScore{93.7}{1.6} & \classScore{86.4}{0.9} & \classScore{89.9}{0.2} & \classScore{90.8}{0.5} & \classScore{0.123}{0.004} \\
      & T-HATS & 5c
        & \classScore{93.4}{1.3} & \classScore{86.5}{0.7} & \classScore{89.8}{0.3} & \classScore{91.0}{0.5} & \classScore{0.103}{0.004}
        & \classScore{94.4}{1.5} & \classScore{87.4}{2.5} & \classScore{90.7}{0.7} & \classBest{91.4}{0.3} & \classScore{0.113}{0.005} \\
      & \textbf{T-HATS} & \textbf{5s}
        & \classScore{93.7}{0.9} & \classBest{87.7}{0.5} & \classBest{90.6}{0.4} & \classScore{91.1}{0.1} & \classBest{0.096}{0.004}
        & \classBest{95.0}{1.8} & \classBest{88.5}{1.5} & \classBest{91.6}{0.3} & \classScore{91.3}{0.6} & \classBest{0.102}{0.004} \\
      \addlinespace[-1.0pt]
      \cmidrule[0.3pt](l{\tabcolsep}){2-13}
      \addlinespace[-1.3pt]
      & T-HATS\(^{\dagger}\) & 5s
        & \classScore{93.7}{0.9} & \classScore{96.3}{0.7} & \classScore{94.9}{0.4} & \classScore{98.0}{0.2} & \classScore{0.061}{0.005}
        & \classScore{95.0}{1.8} & \classScore{95.2}{1.4} & \classScore{95.1}{0.3} & \classScore{97.4}{0.4} & \classScore{0.063}{0.005} \\
    \specialrule{\heavyrulewidth}{0.75pt}{0pt}
  \end{tabular*}
  \par\smallskip
  \begin{minipage}{\textwidth}
    \scriptsize\raggedright
    Mean $\pm$ SD; bold marks the best per column (excluding $\dagger$). $K_{\mathrm{t}}$: 1 (single frame), 5c (five consecutive), 5s (five sparse). $\dagger$: T-HATS (5s) excluding entities without a valid segment.
  \end{minipage}
\end{table*}

As shown in Table~\ref{tab:relevance-prominence}~(A), \ac{T-HATS} achieves binary relevance performance comparable to that of \acs{HATS}, trading slightly lower \ac{P} for higher \ac{R} (\ac{F1}: 90.6\% vs.\ 90.3\%) with a lower \ac{MAE}.
This modest all-\ac{GT} gain reflects the reference-anchored formulation (which refines existing candidates but cannot recover entities lacking an accepted reference correspondence) and the stricter retention policy (top predicted class other than \textit{no-object} and mask area $\ge 64$~pixels).
On its segmented entities ($\dagger$), however, \ac{T-HATS} outperforms \acs{HATS} in \ac{R} (96.3\% vs.\ 92.2\%), \ac{F1} (94.9\% vs.\ 93.1\%), and \ac{AUC} (98.0\% vs.\ 97.5\%).
On commonly segmented entities, \ac{T-HATS} maintains a consistent margin in \ac{R} and \ac{F1} at slightly lower \ac{P}, rejecting fewer \ac{GT}-relevant entities (3.7\% vs.\ 7.0\%).
This trade-off is particularly desirable for safety-critical perception, where prematurely discarding a relevant entity may prevent subsequent identification of a potentially developing hazard.

\subsubsection{Prominence}

By contrast, \ac{T-HATS} substantially improves prominence classification, as shown in Table~\ref{tab:relevance-prominence}~(B).
Even with \textit{reference-only} ($K_{\mathrm{t}}=1$), \ac{T-HATS} raises \ac{F1} from 84.1\% to 89.9\% and lowers \ac{MAE} from 0.186 to 0.123, primarily through more accurate severity grading. \ac{T-HATS} under-grades 5.3\% of prominent entities as \textit{relevant but not critical} (vs.\ 14.3\% for \acs{HATS}) and over-grades fewer non-critical entities (10.0\% vs.\ 12.5\%).
Without temporal history, these gains stem from the descriptor and head design.
The geometry descriptor encodes image-plane placement, metric lateral offset, vehicle orientation, and ego odometry, while each relation head fuses its own descriptors, and the ordinal severity head explicitly models the prominence threshold ($\theta=2$).
Ablating the geometry descriptor, replacing the ordinal head with a plain softmax, and removing prior knowledge guidance lower \ac{F1} by 4.3, 1.0, and 1.0 percentage points, respectively.

Adding temporal context with five sparsely sampled frames (5s) further improves correctness and coverage, reaching 91.6\% \ac{F1} and reducing \ac{MAE} by another 17\%, while curbing both under- and over-grading. This balance helps mitigate both missed hazards and unnecessary alerts.
Temporal history exposes kinematic cues and refines dynamic descriptors across preceding observations. In particular, expansion-rate and entity-speed estimates each require at least three associated observations. A single frame cannot capture the closing motion informing entity prominence.
At the same frame budget ($K_{\mathrm{t}}=5$), \ac{T-HATS}~(5s) outperforms \ac{T-HATS}~(5c). Spanning 19 frame intervals (about 1.1\,s at 17\,Hz) versus 4 (0.24\,s) yields roughly $23\times$ the sampling-time variance and a better-conditioned expansion-rate regression.
Using all 20 frames provides no further gain (90.7\% \ac{F1}), indicating that temporal span rather than frame count drives the improvement.
Excluding entities without a valid segment ($\dagger$ in Table~\ref{tab:relevance-prominence}) isolates the impact of segmentation failures, raising \ac{T-HATS}~(5s) \ac{F1} to 94.9\% on relevance and 95.1\% on prominence.

In comparison, the \ac{PSG} baselines achieve high \ac{P} (88.5--94.1\%) but recover at most 62.9\% of prominent entities.
{\small Motifs} and {\small VCTree} predict a relation for only 75\% of relevant entities, and {\small PSGTR} for 51\%. Even on their own detections, their \ac{R} reaches only 77--83\%, remaining below \ac{T-HATS}.

\subsubsection{Hazards Prioritization}

\begin{table*}[!t]
  \caption{Hazards Prioritization for All Entities and Relevant Entities Only (Mean $\pm$ SD)}
  \label{tab:hazard-prioritization}
  \vspace{-6pt}
  \centering
  \scriptsize
  \setlength{\tabcolsep}{1.5pt}
  \setlength{\aboverulesep}{1pt}
  \setlength{\belowrulesep}{1.5pt}
  \renewcommand{\arraystretch}{1.0}

  \newcommand{\hazScore}[2]{\textmd{#1\kern0.09em\(\pm\)\kern0.09em#2}}
  \newcommand{\hazBest}[2]{\hazScore{\textbf{#1}}{#2}}

  \begin{tabular*}{\textwidth}{@{\extracolsep{\fill}}llc*{5}{c}@{\hspace{1.2em}}*{5}{c}@{}}
    \toprule
    & & & \multicolumn{5}{c}{\textbf{(A) All entities (\%)}}
          & \multicolumn{5}{c@{}}{\textbf{(B) Relevant entities only (\%)}} \\
    \cmidrule(lr){4-8}\cmidrule(l){9-13}
    Metric & Method & \(K_{\mathrm{t}}\)
      & @1 & @3 & @5 & @10 & @all
      & @1 & @3 & @5 & @10 & @all \\
    \midrule
    \multirow{9}{*}[-2pt]{\textbf{MAP}@\(K\)}
      & \cellcolor[gray]{0.92}\textit{Equal scores} & --
        & 30.0 & 24.9 & 24.0 & 25.7 & 38.7
        & 38.4 & 35.0 & 36.3 & 42.1 & 50.0 \\
      & Motifs~\cite{Motifs} & 1
        & \hazScore{89.4}{1.1} & \hazScore{82.6}{0.5} & \hazScore{79.2}{0.4} & \hazScore{75.3}{0.1} & \hazScore{78.0}{0.3}
        & \hazScore{85.2}{0.7} & \hazScore{77.3}{0.5} & \hazScore{75.2}{0.1} & \hazScore{74.6}{0.2} & \hazScore{78.4}{0.3} \\
      & VCTree~\cite{vctree} & 1
        & \hazScore{89.7}{1.3} & \hazScore{82.5}{0.8} & \hazScore{79.4}{0.7} & \hazScore{75.3}{0.7} & \hazScore{78.2}{0.6}
        & \hazScore{85.4}{2.4} & \hazScore{77.3}{0.8} & \hazScore{75.5}{0.6} & \hazScore{74.7}{0.7} & \hazScore{78.5}{0.7} \\
      & PSGTR~\cite{yang2022psg} & 1
        & \hazScore{86.6}{1.2} & \hazScore{76.1}{0.6} & \hazScore{70.2}{1.0} & \hazScore{62.8}{0.9} & \hazScore{68.1}{0.8}
        & \hazScore{82.4}{1.3} & \hazScore{72.0}{0.7} & \hazScore{68.8}{0.8} & \hazScore{67.9}{0.6} & \hazScore{73.2}{0.6} \\
    \addlinespace[1.5pt]
      & HATS~\cite{HATS} & 1
        & \hazScore{96.7}{0.6} & \hazScore{95.3}{0.3} & \hazScore{94.4}{0.3} & \hazScore{93.0}{0.3} & \hazScore{93.5}{0.3}
        & \hazScore{95.5}{0.8} & \hazScore{93.5}{0.4} & \hazScore{92.8}{0.5} & \hazScore{92.2}{0.6} & \hazScore{93.3}{0.5} \\
      & T-HATS & 1
        & \hazScore{98.4}{0.3} & \hazScore{97.0}{0.7} & \hazScore{96.3}{0.6} & \hazScore{95.0}{0.5} & \hazScore{95.2}{0.4}
        & \hazScore{97.4}{0.2} & \hazScore{96.1}{0.8} & \hazScore{95.6}{0.5} & \hazScore{94.9}{0.4} & \hazScore{95.6}{0.4} \\
      & T-HATS & 5c
        & \hazScore{98.4}{0.5} & \hazScore{97.4}{0.6} & \hazScore{96.7}{0.4} & \hazScore{95.2}{0.5} & \hazScore{95.4}{0.4}
        & \hazScore{97.6}{0.3} & \hazScore{96.4}{0.4} & \hazScore{95.6}{0.3} & \hazScore{94.9}{0.3} & \hazScore{95.7}{0.3} \\
      & \textbf{T-HATS} & \textbf{5s}
        & \hazBest{99.1}{0.1} & \hazBest{98.0}{0.2} & \hazBest{97.2}{0.3} & \hazBest{95.6}{0.3} & \hazBest{95.8}{0.3}
        & \hazBest{98.3}{0.2} & \hazBest{97.1}{0.3} & \hazBest{96.3}{0.5} & \hazBest{95.5}{0.4} & \hazBest{96.2}{0.4} \\
    \cmidrule[0.3pt]{2-13}
      & T-HATS\(^{\dagger}\) & 5s
        & \hazScore{99.4}{0.1} & \hazScore{98.7}{0.1} & \hazScore{98.2}{0.1} & \hazScore{97.7}{0.1} & \hazScore{98.1}{0.1}
        & \hazScore{99.0}{0.0} & \hazScore{98.1}{0.1} & \hazScore{97.8}{0.2} & \hazScore{97.7}{0.1} & \hazScore{98.1}{0.1} \\
    \midrule
    \multirow{9}{*}[-2pt]{\textbf{NDCG}@\(K\)}
      & \cellcolor[gray]{0.92}\textit{Equal scores} & --
        & 19.6 & 23.8 & 27.9 & 36.4 & 58.6
        & 38.2 & 45.7 & 52.5 & 64.1 & 74.5 \\
      & Motifs~\cite{Motifs} & 1
        & \hazScore{83.1}{1.2} & \hazScore{80.5}{0.4} & \hazScore{80.6}{0.1} & \hazScore{81.2}{0.1} & \hazScore{88.2}{0.3}
        & \hazScore{84.2}{0.8} & \hazScore{82.1}{0.3} & \hazScore{83.5}{0.3} & \hazScore{86.5}{0.1} & \hazScore{91.1}{0.2} \\
      & VCTree~\cite{vctree} & 1
        & \hazScore{83.3}{1.8} & \hazScore{80.3}{0.8} & \hazScore{80.7}{0.5} & \hazScore{81.1}{0.4} & \hazScore{88.3}{0.5}
        & \hazScore{83.9}{2.0} & \hazScore{81.9}{0.6} & \hazScore{83.4}{0.2} & \hazScore{86.4}{0.3} & \hazScore{91.0}{0.4} \\
      & PSGTR~\cite{yang2022psg} & 1
        & \hazScore{79.0}{1.7} & \hazScore{73.2}{0.9} & \hazScore{71.5}{1.1} & \hazScore{70.4}{0.9} & \hazScore{82.4}{0.7}
        & \hazScore{80.4}{1.5} & \hazScore{76.9}{0.7} & \hazScore{78.0}{0.7} & \hazScore{81.8}{0.5} & \hazScore{88.3}{0.4} \\
    \addlinespace[1.5pt]
      & HATS~\cite{HATS} & 1
        & \hazScore{94.2}{1.1} & \hazScore{94.7}{0.2} & \hazScore{95.3}{0.3} & \hazScore{95.3}{0.3} & \hazScore{96.9}{0.2}
        & \hazScore{94.7}{1.1} & \hazScore{95.0}{0.3} & \hazScore{95.7}{0.3} & \hazScore{96.3}{0.3} & \hazScore{97.5}{0.2} \\
      & T-HATS & 1
        & \hazScore{97.3}{0.4} & \hazScore{96.9}{0.7} & \hazScore{97.1}{0.5} & \hazScore{96.8}{0.4} & \hazScore{98.0}{0.3}
        & \hazScore{97.4}{0.2} & \hazScore{97.3}{0.5} & \hazScore{97.6}{0.4} & \hazScore{97.7}{0.2} & \hazScore{98.6}{0.2} \\
      & T-HATS & 5c
        & \hazScore{97.3}{0.5} & \hazScore{97.4}{0.6} & \hazScore{97.2}{0.3} & \hazScore{96.9}{0.3} & \hazScore{98.1}{0.3}
        & \hazScore{97.6}{0.4} & \hazScore{97.7}{0.4} & \hazScore{97.6}{0.2} & \hazBest{97.8}{0.1} & \hazScore{98.7}{0.1} \\
      & \textbf{T-HATS} & \textbf{5s}
        & \hazBest{98.3}{0.2} & \hazBest{97.9}{0.3} & \hazBest{97.6}{0.3} & \hazBest{97.1}{0.3} & \hazBest{98.3}{0.2}
        & \hazBest{98.3}{0.2} & \hazBest{98.0}{0.3} & \hazBest{97.8}{0.3} & \hazBest{97.8}{0.2} & \hazBest{98.8}{0.2} \\
    \cmidrule[0.3pt]{2-13}
      & T-HATS\(^{\dagger}\) & 5s
        & \hazScore{98.8}{0.1} & \hazScore{98.6}{0.2} & \hazScore{98.6}{0.1} & \hazScore{98.7}{0.1} & \hazScore{99.2}{0.1}
        & \hazScore{98.8}{0.1} & \hazScore{98.7}{0.2} & \hazScore{98.8}{0.2} & \hazScore{99.0}{0.1} & \hazScore{99.4}{0.1} \\
    \midrule
    \multirow{9}{*}[-2pt]{\textbf{MRR}@\(K\)}
      & \cellcolor[gray]{0.92}\textit{Equal scores} & --
        & 9.4 & 16.3 & 19.3 & 22.5 & 24.7
        & 19.2 & 30.4 & 34.4 & 37.6 & 38.6 \\
      & Motifs~\cite{Motifs} & 1
        & \hazScore{74.3}{1.3} & \hazScore{79.4}{0.8} & \hazScore{80.1}{0.7} & \hazScore{80.5}{0.7} & \hazScore{81.0}{0.7}
        & \hazScore{75.2}{1.0} & \hazScore{80.2}{0.6} & \hazScore{81.3}{0.5} & \hazScore{81.9}{0.5} & \hazScore{82.2}{0.5} \\
      & VCTree~\cite{vctree} & 1
        & \hazScore{74.1}{2.6} & \hazScore{79.3}{1.9} & \hazScore{79.9}{1.6} & \hazScore{80.3}{1.5} & \hazScore{80.7}{1.6}
        & \hazScore{74.4}{2.8} & \hazScore{80.0}{2.0} & \hazScore{80.8}{1.5} & \hazScore{81.4}{1.6} & \hazScore{81.8}{1.6} \\
      & PSGTR~\cite{yang2022psg} & 1
        & \hazScore{68.5}{2.1} & \hazScore{71.3}{2.2} & \hazScore{71.9}{2.2} & \hazScore{72.7}{2.1} & \hazScore{73.6}{2.0}
        & \hazScore{69.6}{1.8} & \hazScore{73.6}{1.9} & \hazScore{74.9}{1.8} & \hazScore{76.1}{1.8} & \hazScore{76.6}{1.7} \\
    \addlinespace[1.5pt]
      & HATS~\cite{HATS} & 1
        & \hazScore{90.1}{1.9} & \hazScore{93.7}{1.3} & \hazScore{94.0}{1.2} & \hazScore{94.1}{1.1} & \hazScore{94.1}{1.2}
        & \hazScore{90.5}{1.9} & \hazScore{93.9}{1.3} & \hazScore{94.3}{1.2} & \hazScore{94.3}{1.2} & \hazScore{94.3}{1.2} \\
      & T-HATS & 1
        & \hazScore{95.3}{0.5} & \hazScore{97.0}{0.5} & \hazScore{97.1}{0.5} & \hazScore{97.1}{0.5} & \hazScore{97.2}{0.4}
        & \hazScore{95.5}{0.3} & \hazScore{97.1}{0.4} & \hazScore{97.2}{0.3} & \hazScore{97.3}{0.3} & \hazScore{97.3}{0.3} \\
      & T-HATS & 5c
        & \hazScore{95.5}{0.7} & \hazScore{97.0}{0.6} & \hazScore{97.2}{0.5} & \hazScore{97.2}{0.5} & \hazScore{97.2}{0.5}
        & \hazScore{95.8}{0.8} & \hazScore{97.2}{0.5} & \hazScore{97.3}{0.5} & \hazScore{97.4}{0.5} & \hazScore{97.4}{0.5} \\
      & \textbf{T-HATS} & \textbf{5s}
        & \hazBest{97.1}{0.3} & \hazBest{97.9}{0.3} & \hazBest{98.0}{0.3} & \hazBest{98.0}{0.3} & \hazBest{98.1}{0.3}
        & \hazBest{97.1}{0.3} & \hazBest{97.9}{0.3} & \hazBest{98.0}{0.3} & \hazBest{98.1}{0.3} & \hazBest{98.1}{0.3} \\
    \cmidrule[0.3pt]{2-13}
      & T-HATS\(^{\dagger}\) & 5s
        & \hazScore{97.8}{0.3} & \hazScore{98.7}{0.2} & \hazScore{98.7}{0.2} & \hazScore{98.7}{0.2} & \hazScore{98.8}{0.2}
        & \hazScore{97.8}{0.3} & \hazScore{98.7}{0.2} & \hazScore{98.7}{0.2} & \hazScore{98.7}{0.2} & \hazScore{98.8}{0.2} \\
    \bottomrule
  \end{tabular*}
  \par\smallskip
  \begin{minipage}{\textwidth}
    \scriptsize\raggedright
    Panel (B) excludes entities labeled \textit{irrelevant}. The \textit{Equal scores} baseline assigns the same rank to all entities.
    \(\dagger\)\enspace Evaluation of T-HATS 5s model excludes segmentation failures.
  \end{minipage}
\end{table*}

In Table~\ref{tab:hazard-prioritization}, \ac{T-HATS}~(5s) leads severity-based ranking across all three metrics at every cutoff.
On all entities (Panel~(A)), \ac{T-HATS}~(5s) raises \acs{MRR}@1 to 97.1\% (vs.\ 90.1\% for \acs{HATS} and at most 74.3\% for \ac{PSG} baselines), indicating more reliable placement of a highest-severity entity in the first position, which better directs attention toward the most pressing hazard.
Higher \acs{NDCG} and \acs{MAP} at larger cutoffs confirm better overall ordering.
This advantage persists when evaluation is restricted to \ac{GT}-relevant entities (Panel~(B)), where \acs{MRR} for \ac{T-HATS}~(5s) remains virtually unchanged, indicating that irrelevant entities are almost never ranked ahead of the highest-severity one. 
Although \acs{MAP}@1 drops across every model in Panel~(B) because the easiest threshold (relevance) is excluded, the margin of \ac{T-HATS}~(5s) widens from 9.4 to 12.9 percentage points over the best \ac{PSG} baseline ({\small VCTree}) and from 2.4 to 2.8 percentage points over \acs{HATS}, reflecting stronger discrimination at stricter thresholds.

Much of the gain already appears with single-frame input ($K_{\mathrm{t}}=1$), which raises \acs{MRR}@1 from 90.1\% to 95.3\% over \acs{HATS}, isolating the descriptor and severity-reasoning improvements from historical evidence.
Crucially, gains concentrate where misranking carries the highest safety cost. \ac{AP} at the \textit{imminent} threshold ($\theta=4$) jumps from 91.2\% to 96.0\%, while relevance-threshold \ac{AP} ($\theta=1$) stays equally strong (95.3\% vs.\ 95.4\%).
This gain can be attributed to several components. The geometry descriptor dominates in separating \textit{imminent} from \textit{cautionary} entities, whose removal lowers \acs{MRR}@1 by 4.3 percentage points and degrades all other ranking metrics most sharply. 
Separately ablating six other components lowers \acs{MRR}@1 by 1.2--2.0 percentage points, including self-attention among entity descriptors, temporal context, the temporal residual gate, the ordinal severity head (replaced with softmax), and the semantic or appearance descriptor.
Here, self-attention captures complementary interactions among heterogeneous entity descriptors for more discriminative severity estimation, while the \ac{CORN} head preserves ordinal structure via sequential conditional decisions.

Temporal context helps most over a wider span.
At the same five-frame budget, \ac{T-HATS}~5c~(0.24\,s) add little over $K_{\mathrm{t}}=1$, whereas \ac{T-HATS}~5s~(1.1\,s) reach 97.1\% \acs{MRR}@1.
The gain is largest when the most severe entity is \textit{cautionary} ($y=3$; 91.8\% to 94.9\%), because a wider temporal span captures more informative changes in appearance, geometry, and ego-path relation as urgency emerges from motion.
Such sensitivity supports proactive hazard monitoring, where developing interactions may warrant attention before reaching imminent severity.
As in prominence classification, \ac{T-HATS}~5s matches the full 20-frame window with 75\% fewer frames.

Finally, the $\dagger$ row shows that excluding segmentation failures barely affects top-ranked predictions but impacts deeper cutoffs more strongly, suggesting that segmentation rarely misses the highest-severity entity and mostly omits lower-severity entities, which increasingly affect deeper cutoffs.

\subsubsection{SGDet}

\begin{table*}[!t]
  \caption{Scene Graph Detection on All and Relevant-Only Predicates (Mean $\pm$ SD)}
  \label{tab:sgdet}
  \vspace{-6pt}
  \centering
  \scriptsize
  \setlength{\tabcolsep}{1pt}
  \renewcommand{\arraystretch}{1.0}

  \newcommand{\sgdetScore}[2]{#1\kern0.06em\(\pm\)\kern0.06em#2}
  \newcommand{\sgdetBest}[2]{\sgdetScore{\textbf{#1}}{#2}}

  \begin{tabular*}{\textwidth}{@{}@{\extracolsep{\fill}}llc*{12}{c}@{}}
    \toprule
    & & & \multicolumn{6}{c}{\textbf{(A) All 97 Predicates (\%)}}
        & \multicolumn{6}{c@{}}{\textbf{(B) 96 Predicates Excluding \textit{irrelevant} (\%)}} \\
    \cmidrule(lr){4-9}\cmidrule(l){10-15}
    \addlinespace[-1.5pt]
    Group & Method & \(K_{\mathrm{t}}\)
      & R@20 & mR@20 & R@30 & mR@30 & R@50 & mR@50
      & R@20 & mR@20 & R@30 & mR@30 & R@50 & mR@50 \\
    \addlinespace[-1.5pt]
    \midrule
    \multirow{3}{*}{\shortstack[l]{PSG\\baselines}}
      & Motifs~\cite{Motifs} & 1
        & \sgdetScore{31.5}{0.5} & \sgdetScore{16.8}{0.7} & \sgdetScore{33.4}{0.5}
        & \sgdetScore{17.6}{1.0} & \sgdetScore{33.5}{0.5} & \sgdetScore{17.6}{1.0}
        & \sgdetScore{22.4}{0.5} & \sgdetScore{16.5}{0.7} & \sgdetScore{23.7}{0.6}
        & \sgdetScore{17.3}{1.0} & \sgdetScore{23.7}{0.6} & \sgdetScore{17.3}{1.0} \\
      & VCTree~\cite{vctree} & 1
        & \sgdetScore{31.3}{0.6} & \sgdetScore{16.2}{0.4} & \sgdetScore{33.1}{0.5}
        & \sgdetScore{16.9}{0.3} & \sgdetScore{33.2}{0.5} & \sgdetScore{16.9}{0.3}
        & \sgdetScore{21.5}{0.5} & \sgdetScore{15.8}{0.4} & \sgdetScore{22.8}{0.5}
        & \sgdetScore{16.6}{0.3} & \sgdetScore{22.8}{0.5} & \sgdetScore{16.6}{0.3} \\
      & PSGTR~\cite{yang2022psg} & 1
        & \sgdetScore{30.1}{0.5} & \sgdetScore{18.5}{0.3} & \sgdetScore{30.3}{0.6}
        & \sgdetScore{18.6}{0.4} & \sgdetScore{30.3}{0.6} & \sgdetScore{18.6}{0.4}
        & \sgdetScore{24.5}{0.8} & \sgdetScore{18.3}{0.3} & \sgdetScore{24.7}{0.9}
        & \sgdetScore{18.4}{0.4} & \sgdetScore{24.7}{0.9} & \sgdetScore{18.4}{0.4} \\
    \midrule
    \multirow{5}{*}{\shortstack[l]{HATS\\family}}
      & HATS~\cite{HATS} & 1
        & \sgdetScore{48.5}{0.2} & \sgdetScore{25.9}{2.3} & \sgdetScore{54.3}{0.3}
        & \sgdetScore{34.2}{2.2} & \sgdetScore{55.1}{0.3} & \sgdetScore{35.5}{2.2}
        & \sgdetScore{27.5}{0.4} & \sgdetScore{25.3}{2.4} & \sgdetScore{38.3}{0.6}
        & \sgdetScore{33.8}{2.3} & \sgdetScore{39.7}{0.6} & \sgdetScore{35.1}{2.3} \\
      & T-HATS & 1
        & \sgdetScore{52.0}{1.4} & \sgdetScore{38.6}{1.1} & \sgdetScore{59.2}{2.1}
        & \sgdetScore{49.8}{0.5} & \sgdetScore{59.9}{2.3} & \sgdetScore{51.1}{0.9}
        & \sgdetScore{41.9}{0.5} & \sgdetScore{38.3}{1.2} & \sgdetScore{55.4}{1.5}
        & \sgdetScore{49.6}{0.4} & \sgdetScore{56.8}{1.7} & \sgdetScore{50.9}{0.9} \\
      & T-HATS & 5c
        & \sgdetScore{52.7}{1.3} & \sgdetScore{41.5}{1.6} & \sgdetScore{60.2}{2.3}
        & \sgdetScore{53.8}{0.4} & \sgdetScore{60.9}{2.6} & \sgdetScore{55.3}{0.2}
        & \sgdetScore{43.4}{1.7} & \sgdetScore{41.2}{1.6} & \sgdetScore{57.5}{0.9}
        & \sgdetScore{53.7}{0.5} & \sgdetScore{58.8}{1.3} & \sgdetScore{55.2}{0.2} \\
      & \textbf{T-HATS} & \textbf{5s}
        & \sgdetBest{54.9}{1.1} & \sgdetBest{45.3}{0.0} & \sgdetBest{63.5}{2.1}
        & \sgdetBest{60.1}{1.9} & \sgdetBest{64.5}{2.2} & \sgdetBest{62.3}{2.5}
        & \sgdetBest{47.2}{0.5} & \sgdetBest{45.1}{0.0} & \sgdetBest{63.5}{2.0}
        & \sgdetBest{60.1}{1.9} & \sgdetBest{65.3}{2.2} & \sgdetBest{62.3}{2.5} \\
      \addlinespace[-1.0pt]
      \cmidrule[0.3pt]{2-15}
      \addlinespace[-1.3pt]
      & T-HATS\(^{\dagger}\) & 5s
        & \sgdetScore{67.6}{0.8} & \sgdetScore{49.0}{0.2} & \sgdetScore{78.2}{1.9}
        & \sgdetScore{65.1}{2.0} & \sgdetScore{79.4}{2.1} & \sgdetScore{67.4}{2.6}
        & \sgdetScore{51.8}{0.6} & \sgdetScore{48.4}{0.3} & \sgdetScore{69.7}{2.1}
        & \sgdetScore{64.8}{2.0} & \sgdetScore{71.6}{2.4} & \sgdetScore{67.1}{2.7} \\
    \specialrule{\heavyrulewidth}{0.75pt}{0pt}
  \end{tabular*}
  \par\smallskip
  \begin{minipage}{\textwidth}
    \scriptsize\raggedright
    \(\dagger\)\enspace Evaluation of the T-HATS 5s model excludes segmentation failures.
    Panel (A) evaluates all predicates, while panel (B) evaluates the remaining 96 after excluding \textit{irrelevant}.
  \end{minipage}
\end{table*}

Table~\ref{tab:sgdet} shows that \ac{T-HATS}~(5s) significantly improves complete predicate recovery across all cutoffs, outperforming \acs{HATS} and \ac{PSG} baselines in every column, particularly for relevant relations.
We anchor the primary discussion on Panel~(B) at $K=50$, which isolates relation prediction on relevant entities where the cutoff rarely truncates predictions (27 labeled entities per image on average and 72\% images with more than 20). Here, \ac{T-HATS}~(5s) recovers the exact predicate for 65.3\% of relevant entities, versus 39.7\% for \acs{HATS} and at most 24.7\% for \ac{PSG} baselines. This gain persists across the 80 observed relevant predicates, where \acs{mR}@50 reaches 62.3\% (only 3.0 percentage points below \acs{R}@50), while baselines drop to 16.6\%--18.4\%, demonstrating that \ac{T-HATS} resists predicate frequency bias.
Exact predicate recovery supplies downstream systems with structured, explicit cues on how, where, and how urgently an entity affects ego-vehicle travel.

Relative to \acs{HATS}, \ac{T-HATS}~(\(K_{\mathrm{t}}{=}1\)) already raises relevant \acs{R}@50 by 17.1 percentage points. 
Against $K_{\mathrm{t}}=1$, \ac{T-HATS}~(5c) add 2.0 in \acs{R}@50 and 4.3 in \acs{mR}@50, whereas the wider sparse span (5s) adds 8.5 and 11.4, respectively, showing that the temporal span delivers far larger gains than short consecutive density.
Moreover, temporal gains concentrate in the long tail, raising \acs{R}@50 on the rarest third from 36.4\% to 51.4\%, which doubles the increase on the most frequent third and narrows the frequent-to-rare gap from 21.9 to 14.4 percentage points. Improved recognition of infrequent predicates is particularly important in traffic environments, where uncommon interactions can still carry severe safety consequences.

Unlike \ac{HP}, which depends only on severity ordering, \ac{SGDet} requires exact prediction of mechanism, side, and severity. 
Among relevant entities classified as relevant, \ac{T-HATS}~($K_{\mathrm{t}}=1$) already improves per-attribute accuracy over \acs{HATS} (mechanism: 71.8\% to 80.0\%; side: 85.0\% to 94.0\%; severity: 72.9\% to 85.4\%), cutting multi-attribute errors (two or three wrong attributes) from 14.6\% to 5.6\%.
Adding sparse temporal context (5s) pushes these accuracies to 85.2\%, 95.5\%, and 90.3\%, lowering multi-attribute errors further to 3.2\%, more than a fourfold reduction from \acs{HATS} that leaves most remaining mistakes confined to a single attribute.
Notably, temporal cues deliver their largest gains on mechanism and severity, confirming that multi-frame history primarily clarifies \textit{how} a hazard unfolds and \textit{how urgent} it is rather than its relative side.
Section~\ref{sec:relation_ablation} details the per-attribute decomposition.
Ablations relative to \ac{T-HATS}~(5s) (65.3\% \acs{R}@50 / 62.3\% \acs{mR}@50) show three drop tiers (percentage points).
Removing geometry causes the steepest loss (25.1 / 29.1), over twice any other drop, pulling \acs{R}@50 nearly back to \acs{HATS} (40.2\% vs.\ 39.7\%).
Next are instance embeddings, self-attention, and temporal context (8.5--9.2 / 10.2--12.0), followed closely by prior knowledge, ordinal decoding, and \ac{ERES} (7.3--7.8 / 7.9--8.8).
Appearance, semantic, and path-context descriptors plus the temporal residual gate form a refinement tier (5.3--5.9 / 6.0--6.6).
Notably, removing geometry, temporal context, or instance embeddings cuts \acs{mR}@50 by 2.8--4.0 points more than \acs{R}@50, revealing their value for rare predicates.

The advantage of \ac{T-HATS}~(5s) over the \ac{PSG} baselines exposes two compounding bottlenecks in those methods, lower entity coverage and flat predicate classification. Baseline detectors produce no relation for 25\% ({Motifs}, {\small VCTree}) and 49\% ({\small PSGTR}) of relevant entities, versus 9\% for \ac{T-HATS}~(5s).
Moreover, treating the 96 mechanism--side--severity combinations as mutually exclusive classes deprives rare predicates of shared attribute supervision. Accordingly, \acs{R} on the rarest third of predicates is only 7\%--9\% for the baselines, versus 24.6\% for \acs{HATS} and 51.4\% for \ac{T-HATS}~(5s), both of which factorize the three attributes across shared descriptors.

Finally, excluding segmentation failures ($\dagger$) reveals that the remaining segmentation bottleneck affects all-entity coverage far more than hazard-relevant detection, raising \acs{R}@50 by 14.9 percentage points in Panel~(A) versus 6.3 in Panel~(B).
Misses occur over three times as often on irrelevant entities as on relevant ones (30\% vs.\ 9\%), indicating that upstream segmentation errors fall disproportionately outside the relevant subset. Still, missing relevant entities leaves meaningful headroom.

\subsubsection{Relation}
\label{sec:relation_ablation}

\newcommand{\ms}[2]{#1${\pm}$#2}
\newcommand{\msb}[2]{\textbf{#1}${\pm}$#2}

\begin{table*}[t]
\centering
\caption{Relation Prediction (\%) for Effect Mechanism, Relative Side, and Severity Level (Mean $\pm$ SD)}
\label{tab:relation-prediction}
\vspace{-6pt}
\scriptsize
\setlength{\tabcolsep}{1.6pt}
\renewcommand{\arraystretch}{1.08}
\begin{tabular*}{\textwidth}{@{\extracolsep{\fill}}l *{4}{c}@{\hspace{4pt}}c @{\hspace{8pt}} *{4}{c}@{\hspace{4pt}}c @{\hspace{8pt}} *{4}{c}@{\hspace{4pt}}c@{}}
\toprule
& \multicolumn{5}{c}{\textbf{Effect Mechanism}} & \multicolumn{5}{c}{\textbf{Relative Side}} & \multicolumn{5}{c}{\textbf{Severity Level}} \\
\addlinespace[-1.5pt]
\cmidrule(lr){2-6}\cmidrule(lr){7-11}\cmidrule(l){12-16}
\addlinespace[-2pt]
Metric & HATS [6] & $1$ & $5\text{c}$ & \textbf{5s} & $5\text{s}^\dagger$
       & HATS [6] & $1$ & $5\text{c}$ & \textbf{5s} & $5\text{s}^\dagger$
       & HATS [6] & $1$ & $5\text{c}$ & \textbf{5s} & $5\text{s}^\dagger$ \\
\addlinespace[-2pt]
\midrule
R@1  & \ms{61.9}{0.8} & \ms{70.8}{0.2} & \ms{71.5}{0.2} & \msb{74.6}{1.6} & \ms{82.0}{1.7}
     & \ms{73.8}{0.3} & \ms{81.9}{0.8} & \ms{81.4}{0.7} & \msb{83.5}{0.8} & \ms{91.8}{0.8}
     & \ms{63.2}{0.2} & \ms{75.0}{0.3} & \ms{75.6}{0.6} & \msb{78.9}{1.1} & \ms{86.7}{1.1} \\
R@2  & \ms{75.2}{0.4} & \ms{82.3}{0.0} & \ms{81.9}{0.6} & \msb{83.3}{0.7} & \ms{91.5}{0.8}
     & \ms{86.5}{0.1} & \ms{87.0}{0.3} & \ms{86.4}{0.6} & \msb{87.5}{0.4} & \ms{96.1}{0.5}
     & \ms{84.0}{0.1} & \ms{86.4}{0.3} & \ms{85.8}{0.6} & \msb{87.1}{0.6} & \ms{95.7}{0.7} \\
R@3  & \ms{81.0}{1.0} & \ms{85.0}{0.2} & \ms{84.4}{0.6} & \msb{85.9}{0.7} & \ms{94.4}{0.8}
     & \ms{86.7}{0.0} & \ms{87.1}{0.2} & \ms{86.5}{0.6} & \msb{87.6}{0.4} & \ms{96.3}{0.6}
     & \ms{86.5}{0.0} & \ms{87.0}{0.2} & \ms{86.4}{0.6} & \msb{87.6}{0.4} & \ms{96.2}{0.6} \\
\addlinespace[2pt]
mR@1 & \ms{62.0}{1.5} & \ms{71.5}{0.4} & \ms{73.0}{0.6} & \msb{75.7}{1.2} & \ms{82.9}{1.1}
     & \ms{74.1}{0.1} & \ms{82.1}{0.7} & \ms{81.6}{0.6} & \msb{83.6}{0.8} & \ms{91.7}{0.8}
     & \ms{66.0}{0.2} & \ms{78.5}{0.9} & \ms{79.2}{1.0} & \msb{82.1}{1.1} & \ms{88.1}{0.9} \\
mR@2 & \ms{77.3}{0.8} & \ms{84.0}{0.2} & \ms{84.0}{0.3} & \msb{84.7}{0.6} & \ms{92.7}{0.7}
     & \ms{86.3}{0.1} & \ms{86.8}{0.3} & \ms{86.2}{0.6} & \msb{87.5}{0.4} & \ms{95.9}{0.5}
     & \ms{85.3}{0.3} & \ms{89.5}{0.1} & \ms{89.0}{0.5} & \msb{89.7}{0.8} & \ms{96.4}{0.7} \\
mR@3 & \ms{83.2}{1.0} & \ms{86.8}{0.1} & \ms{86.5}{0.3} & \msb{87.3}{0.8} & \ms{95.6}{0.8}
     & \ms{86.5}{0.0} & \ms{86.9}{0.2} & \ms{86.3}{0.6} & \msb{87.6}{0.5} & \ms{96.0}{0.6}
     & \ms{89.6}{0.1} & \ms{90.1}{0.1} & \ms{89.7}{0.3} & \msb{90.4}{0.4} & \ms{97.2}{0.4} \\
\addlinespace[2pt]
F1   & \ms{64.4}{0.8} & \ms{73.1}{0.1} & \ms{74.2}{0.5} & \msb{77.1}{1.8} & \ms{80.8}{1.9}
     & \ms{76.8}{0.3} & \ms{84.5}{1.0} & \ms{84.5}{0.2} & \msb{86.3}{1.1} & \ms{90.5}{1.1}
     & \ms{65.8}{0.2} & \ms{77.4}{0.6} & \ms{78.5}{0.2} & \msb{81.6}{1.6} & \ms{85.5}{1.6} \\
AP   & \ms{63.2}{0.9} & \ms{74.2}{0.2} & \ms{74.8}{0.3} & \msb{77.2}{1.5} & \ms{84.5}{1.4}
     & \ms{74.9}{0.4} & \ms{80.2}{0.6} & \ms{80.3}{0.7} & \msb{81.8}{0.9} & \ms{89.7}{0.8}
     & \ms{70.5}{0.5} & \ms{81.7}{0.6} & \ms{81.8}{0.3} & \msb{83.6}{0.9} & \ms{89.7}{0.7} \\
\bottomrule
\multicolumn{16}{@{}l@{}}{\rule{0pt}{8pt}
Columns $1$, $5\text{c}$, and $5\text{s}$ denote T-HATS with $K_{\mathrm{t}}{=}1$, $5\text{c}$, and $5\text{s}$.
$^\dagger$T-HATS~(5s), excluding segmentation failures.
}
\end{tabular*}
\end{table*}

Table~\ref{tab:relation-prediction} evaluates effect mechanism, relative side, and severity level separately for each relevant entity.
\ac{T-HATS}~(5s) attains the highest mean on every metric across all three subtasks. Its \acs{R}@1 reaches 74.6\%, 83.5\%, and 78.9\% on mechanism, side, and severity, exceeding \acs{HATS} by 12.7, 9.7, and 15.7 percentage points, respectively,
with comparable gains in \acs{mR}@1 (13.7 / 9.5 / 16.1) and \acs{AP} (14.0 / 6.9 / 13.1). 

Notably, 70\%--84\% of the overall \acs{R}@1 gain over \acs{HATS} already appears with single-frame \ac{T-HATS}~($K_{\mathrm{t}}=1$), even with \ac{RATA} bypassed.
Fusing heterogeneous descriptors via per-head \ac{DAP} separates many conflict configurations from static cues alone, yielding the largest per-mechanism gains on \acs{HATS} weakest classes.
On severity, the three prominent levels rise by 12--17 points, versus 4 points for the non-critical level.

\begin{figure}[!t]
    \centering
    \includegraphics[width=\columnwidth]{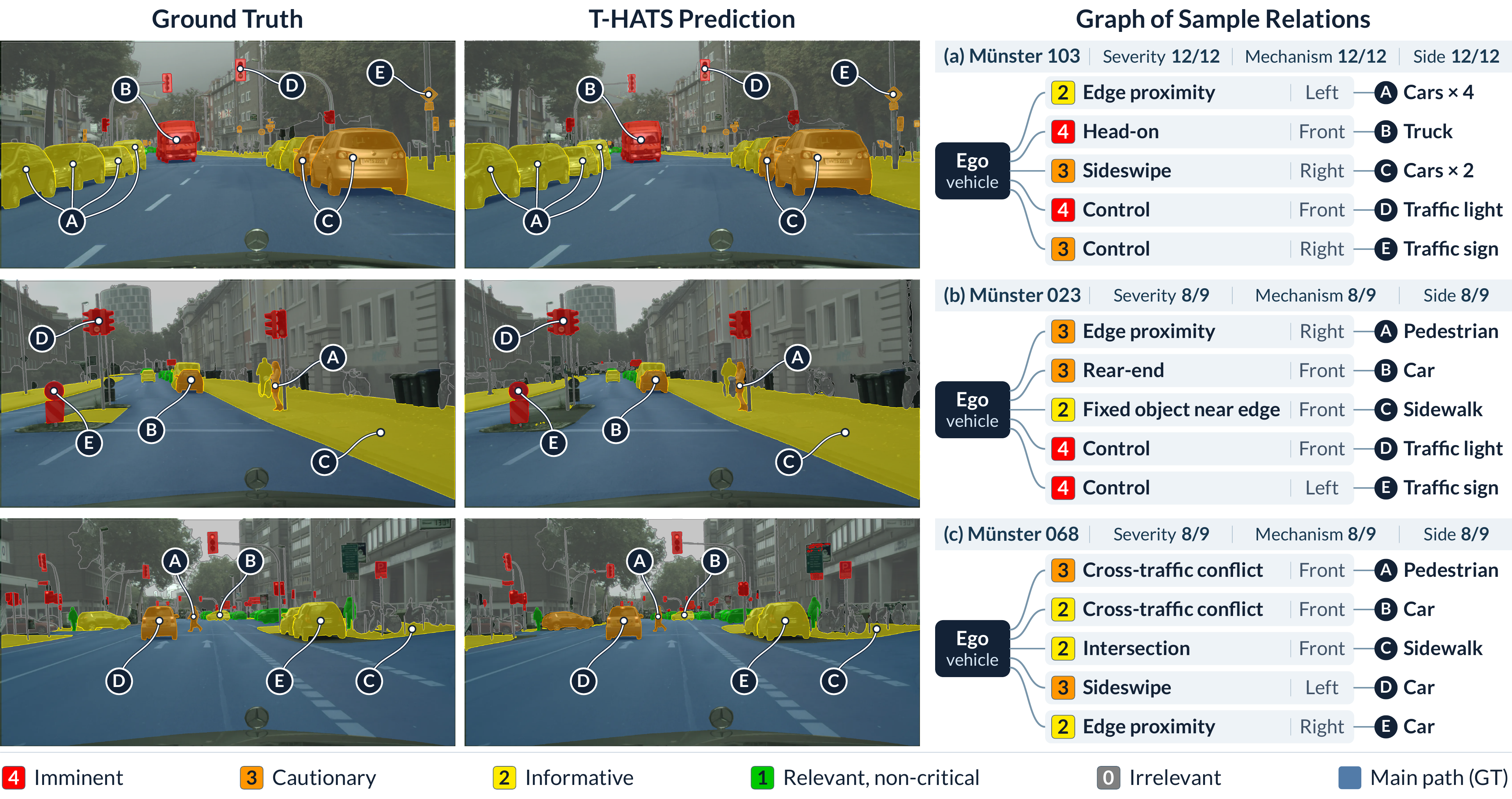}
    \par\vspace{-6pt}
    \caption{Qualitative results of T-HATS~(5s). Predicted entity masks are color-coded by inferred severity level. Blue denotes the ego path (GT mask shown for reference). The rightmost column shows the selected correctly predicted relations, with lettered markers linking entities to graph nodes. Entities sharing identical relations are grouped for clarity. Fractions report attribute-wise agreement over all prominent GT entities.}
    \label{fig:qualitative}
\end{figure}

Crucially, temporal span, rather than frame count, drives the remaining improvement. 
Relative to $K_{\mathrm{t}}=1$, \ac{T-HATS}~(5c) shifts \acs{R}@1 by at most 0.7 points and lowers \acs{R}@3 by 0.6 across all three subtasks. Although head-on and rear-end gain 7.6 and 5.6, edge proximity (the most frequent mechanism) drops by 2.1. 
By contrast, \ac{T-HATS}~(5s) surpasses 5c on every subtask by 2.1--3.3 points in \acs{R}@1 and 2.0--2.9 in \acs{mR}@1, improving severity by 2.1--4.7 points at every level, confirming that wider temporal coverage is needed to disambiguate evolving interactions.
Even with temporal context, effect mechanism remains the hardest attribute. 
Extending from $K_{\mathrm{t}}=1$ to 5s yields the largest additional mechanism gains (5.2--8.4 percentage points) on rear-end, sideswipe, head-on, and fixed-object near the edge.
Such gains are practically important as spatially similar traffic entities can reflect substantially different mechanisms and urgency (Fig.~\ref{fig:qualitative}).
Relative side, governed largely by single-frame geometry, gains least across both transitions.

Ablating \ac{T-HATS}~(5s) clarifies the functional role of each component (all deltas in percentage points).
Removing the geometry descriptor collapses top-1 ordering, lowering \acs{R}@1 by 6.4 on mechanism, 19.9 on side, and 11.3 on severity, yet barely affects side and severity \acs{R}@3 (0.3 and 0.4). Without it, the correct side is usually ranked second (\acs{R}@2 of 82.9\% versus \acs{R}@1 of 63.6\%, with \acs{R}@3 at 87.3\%), indicating that ego-path-relative geometry mainly separates neighboring sides rather than gating relevance.
Conversely, removing \ac{ERES} causes the largest \acs{R}@3 drop across all subtasks (1.9--2.0), closely matching the fall in segmented relevant recall (96.3\% to 94.4\%).
Overall \acs{R}@1 also declines by 2.8--4.6, with a 7.0-point loss on non-critical severity \acs{R}@1. 
Given that the severity head alone gates relevance without \ac{ERES}, these results suggest that path-conditioned relevance estimation helps separate relevant low-severity entities from irrelevant ones.
Among the remaining cues, removing instance embeddings penalizes mechanism (6.2 \acs{R}@1 / 7.6 \acs{mR}@1) and severity (4.9 / 4.4) most, especially multi-road-user conflicts including head-on, rear-end, intersection, and cross-traffic (roughly 8--12 points), showing reliance on per-frame query evidence beyond semantic class.
Removing prior knowledge guidance penalizes mechanism most (4.1 \acs{R}@1, vs.\ 3.4 on severity and 1.9 on side), driven largely by fixed-object (17.2) and sideswipe (8.5), consistent with linking object classes to typical mechanisms.
Replacing ordinal decoding with softmax lowers severity \acs{R}@1 by 4.4 and reduces conditional severity accuracy (\acs{R}@1/\acs{R}@3) and \acs{F1} by 4.0--4.1, indicating that treating severity levels as independent classes forfeits their monotonic ordering and primarily degrades level discrimination.
Appearance, semantic, and path-context removals yield smaller \acs{R}@1 drops (1.3--3.3), acting as secondary refinements.

Finally, excluding segmentation failures ($\dagger$) raises \acs{R}@1 by 7.4--8.3 points (\acs{R}@3 by 8.5--8.7) without altering conditional side or severity accuracy (95.3\% and 90.1\%), indicating that the roughly 9\% upstream segmentation failure rate constitutes the single largest remaining bottleneck for relation prediction.

\subsubsection{Risk Assessment}
\begin{table}[!t]
  \caption{Risk Assessment on Lane-Change Datasets (Mean $\pm$ SD)}
  \label{tab:honda571-risk}
  \vspace{-6pt}
  \centering
  \scriptsize
  \setlength{\tabcolsep}{1pt}
  \renewcommand{\arraystretch}{1.05}

  \newcommand{\riskGroup}[3]{%
    \multicolumn{6}{@{}l@{}}{\textbf{#1}, Protocol~#2 (\textit{#3})}%
  }
  \newcommand{\riskScore}[2]{#1\(\pm\)#2}
  \newcommand{\riskBest}[2]{\riskScore{\textbf{#1}}{#2}}

  \begin{tabular*}{\columnwidth}{@{\extracolsep{\fill}}l*{5}{c}@{}}
    \toprule
    \multirow{2}{*}{Metric}
      & CNN+LSTM & MRGCN & MRGIN & HATS~\cite{HATS} & \textbf{T-HATS}\textsuperscript{\ddag} \\
      & \cite{CNNrisky} & \cite{roadscene2vec} & \cite{roadscene2vec}
      & R50, \(K{=}1\) & Swin-L, \(K{=}1\) \\
    \addlinespace[-0.5pt]
    \midrule
    \riskGroup{Honda-571}{A}{Random splits} \\
    \addlinespace[1pt]
    MCC & \riskScore{0.104}{0.068} & \riskScore{0.488}{0.044} & \riskScore{0.540}{0.036} & \riskScore{0.330}{0.062} & \riskBest{0.545}{0.051} \\
    F1  & \riskScore{0.270}{0.080} & \riskScore{0.566}{0.059} & \riskScore{0.612}{0.047} & \riskScore{0.446}{0.065} & \riskBest{0.624}{0.042} \\
    AUC & \riskScore{0.603}{0.052} & \riskScore{0.849}{0.033} & \riskScore{0.862}{0.021} & \riskScore{0.757}{0.025} & \riskBest{0.867}{0.033} \\
    AP  & \riskScore{0.265}{0.034} & \riskScore{0.627}{0.057} & \riskBest{0.685}{0.047} & \riskScore{0.446}{0.047} & \riskScore{0.629}{0.058} \\
    \midrule
    \riskGroup{Honda-571}{B}{Grouped by drive} \\
    \addlinespace[1pt]
    MCC & \riskScore{0.121}{0.106} & \riskScore{0.528}{0.055} & \riskScore{0.523}{0.082} & \riskScore{0.317}{0.054} & \riskBest{0.570}{0.078} \\
    F1  & \riskScore{0.229}{0.158} & \riskScore{0.583}{0.049} & \riskScore{0.565}{0.092} & \riskScore{0.423}{0.064} & \riskBest{0.615}{0.095} \\
    AUC & \riskScore{0.633}{0.057} & \riskScore{0.886}{0.028} & \riskScore{0.899}{0.028} & \riskScore{0.754}{0.059} & \riskBest{0.908}{0.025} \\
    AP  & \riskScore{0.276}{0.044} & \riskScore{0.700}{0.073} & \riskScore{0.718}{0.068} & \riskScore{0.438}{0.068} & \riskBest{0.720}{0.054} \\
    \midrule
    \riskGroup{syn-1043}{A}{Random splits} \\
    \addlinespace[1pt]
    MCC & \riskScore{0.486}{0.062} & \riskScore{0.858}{0.035} & \riskScore{0.853}{0.041} & \riskScore{0.757}{0.038} & \riskBest{0.883}{0.045} \\
    F1  & \riskScore{0.548}{0.053} & \riskScore{0.877}{0.030} & \riskScore{0.873}{0.035} & \riskScore{0.785}{0.034} & \riskBest{0.898}{0.039} \\
    AUC & \riskScore{0.839}{0.042} & \riskScore{0.959}{0.020} & \riskScore{0.936}{0.019} & \riskScore{0.959}{0.013} & \riskBest{0.988}{0.007} \\
    AP  & \riskScore{0.606}{0.093} & \riskScore{0.907}{0.030} & \riskScore{0.892}{0.026} & \riskScore{0.850}{0.040} & \riskBest{0.950}{0.036} \\
    \bottomrule
  \end{tabular*}
  \par\vspace{2pt}
    \begin{minipage}{\columnwidth}
      \raggedright
      \textsuperscript{\ddag}Protocol~C (trained on syn-1043, tested on all Honda-571 clips): a linear classifier on the scene-level count token reaches MCC~$0.471$, F1~$0.563$, and AUC~$0.856$.
    \end{minipage}
\end{table}

Table~\ref{tab:honda571-risk} shows that entity-level hazard predictions from a frozen \ac{T-HATS} front end support competitive clip-level risk assessment through a lightweight aggregation head.
On Honda-571, \ac{T-HATS} performs comparably to {\small MRGIN} in \ac{MCC}, \ac{F1}, and \ac{AUC} on \textit{Protocol~A}, without degradation under the stricter, drive-disjoint \textit{Protocol~B}, indicating generalization across unseen recordings rather than reliance on source-drive shortcuts.
By contrast, the pixel-based {\small CNN}+{\small LSTM} baseline stays near chance (MCC $\approx 0.1$), illustrating the limits of raw-pixel learning with only 342 training clips relative to structured scene-level representations.
On syn-1043, \ac{T-HATS} delivers its clearest advantage (\ac{AUC} 0.988, \ac{AP} 0.950), outperforming {\small MRGCN} and {\small MRGIN} on all 10 splits in \ac{AUC} and 9 of 10 in \ac{AP}.
Even with a frozen front end, task-oriented entity cues transfer effectively. Soft relation predictions preserve uncertainty and severity--mechanism counts summarize collective hazard evidence, aggregated by set interaction and observation attention into a clip-level decision.
Thus, entity-level representations support risk assessment in new environments with only clip-level labels, avoiding fine-grained annotation.
In a separate cross-domain \textit{Protocol~C} (syn-1043 to all Honda-571 clips), a linear classifier on the clip mean and maximum of $\mathbf{c}_u^{\mathrm{cnt}}$ (Eq.~\eqref{eq:risk-count-summary}) reaches \ac{MCC}~$0.471\pm0.031$ and \ac{AUC}~0.856,
within 0.011 of the in-domain full risk head (0.867 on Protocol~A),
indicating synthetic-to-real transfer of \ac{T-HATS} hazard judgments.

\section{Conclusion}
This paper presented \ac{T-HATS}, a temporal extension of \ac{HATS}, that operates on a short clip ending at an annotated reference frame to predict ego-centric, hazard-aware traffic scene graphs.
Associating reference entities backward across preceding frames, \ac{T-HATS} estimates path-conditioned relevance with \ac{ERES}, refines dynamic and context streams via \ac{RATA}, and fuses static and refined descriptors conditioned on the shared path token using per-head \ac{DAP}.
With prior knowledge guidance, it then decodes severity level, alongside effect mechanism and relative side for relevant entities.

To support evaluation, we augmented 1,500 Cityscapes clips with 37,528 entity-level severity annotations (19,320 relevant with additional relational attributes) via an interactive portal.

Experiments demonstrated that \ac{T-HATS} outperformed \ac{HATS} and all \ac{PSG} baselines.
In particular, with five sparse frames, \ac{T-HATS} beats \ac{HATS} across relation prediction ($+$9.7 to $+$15.7 percentage points in \acs{R}@1), prominence classification (\ac{F1} 91.6\%), relevant-entity \ac{SGDet} (65.3\% \acs{R}@50, with strong gains on rare predicates), and \ac{HP} (97.1\% \acs{MRR}@1).

Three findings emerge.
First, \ac{T-HATS} ($K_{\mathrm{t}}=1$) captures the largest share of improvement over \ac{HATS}, highlighting the redesigned descriptors, relevance estimation, and factorized heads.
Second, ablations show complementary roles. In particular, geometry governs attribute discrimination and prioritization. Instance embeddings and knowledge priors strengthen mechanism prediction. \ac{ERES} lifts severity and top-3 recall, while \ac{CORN} preserves severity ordering.
Third, temporal span outweighs frame density. Sparse 5-frame coverage matches a 20-frame window with 75\% fewer frames, whereas short consecutive 5-frame histories offer little consistent benefit.

Downstream, a lightweight risk-assessment head on frozen \ac{T-HATS} outputs far surpassed the raw-pixel baseline, while remaining competitive on Honda-571 Protocol~A, leading every metric without degradation under drive-disjoint Protocol~B, and achieved the clearest gains on syn-1043.
A linear classifier on syn-1043 count summaries also approached the in-domain Honda-571 head, suggesting synthetic-to-real hazard transfer.

However, upstream segmentation remains the primary bottleneck, and Cityscapes restricts observable history to roughly 1.1\,s with only the final frame labeled.
Future work will jointly adapt the segmenter with relation model, extending \ac{T-HATS} to longer annotated horizons.
Combining hazard-aware \acp{TSG} with trajectory prediction or time-to-conflict estimation could anticipate upcoming relations and issue warnings before a hazard becomes critical, guided by temporal crash-event priors added to the traffic accident \ac{KG}.
Finally, integrating \ac{T-HATS} relations into risk-aware planning and control would link interpretable perception to proactive driving decisions.

\section*{Acknowledgment}

Authors used OpenAI ChatGPT and Google Gemini to assist with grammar checking and language polishing. All AI-assisted content was carefully reviewed, edited and verified by the authors, who retain full responsibility for the manuscript, experiments, and conclusions.

\bibliographystyle{ieeetr}
\bibliography{reference}

\end{document}